\pdfoutput=1
\PassOptionsToPackage{hidelinks}{hyperref}
\documentclass[pdflatex,sn-nature]{sn-jnl}
\unnumbered 

\makeatletter
\AtBeginDocument{%
  \setlength{\@tempdima}{\oddsidemargin}%
  \addtolength{\@tempdima}{\evensidemargin}%
  \divide\@tempdima by 2%
  \setlength{\oddsidemargin}{\@tempdima}%
  \setlength{\evensidemargin}{\@tempdima}%
}%
\makeatother

\usepackage{amsmath,amssymb,amsfonts}
\usepackage{graphicx}
\usepackage{textcomp}
\usepackage{booktabs}
\usepackage{tabularx}
\usepackage{array}
\usepackage{url}

\graphicspath{{./figures/}{./}}

\setcitestyle{super}

\DeclareMathOperator{\BiLSTM}{BiLSTM}

\newcounter{edfig}

\begin{document}

\title{How Much of the Night Do You Need? Task-Specific Temporal 
Budgeting for Polysomnography Prediction with Foundation Models}

\author*[1]{\fnm{Boshra} \sur{Khajehpiri}}\email{boshra.khajehpiri.1@ens.etsmtl.ca}
\author[2]{\fnm{Fiona} \sur{C. Baker}}
\author[3]{\fnm{Massimiliano} \sur{de Zambotti}}
\author[1]{\fnm{Eric} \sur{Granger}}
\author[1]{\fnm{Mohamad} \sur{Forouzanfar}}

\affil*[1]{\orgdiv{LIVIA, ILLS, Dept. of Systems Engineering}, \orgname{École de technologie supérieure ÉTS, Université du Québec},
           \orgaddress{\city{Montreal}, \state{QC}, \country{Canada}}}
\affil[2]{\orgdiv{Center for Health Sciences}, \orgname{SRI International},
          \orgaddress{\city{Menlo Park, CA}, \country{USA}}}
\affil[3]{\orgname{Ouraring Inc},
          \orgaddress{\city{San Francisco, CA}, \country{USA}}}

\abstract{Overnight polysomnography (PSG) captures physiological dynamics from micro-events 
of seconds to sleep architecture spanning hours, yet how much temporal context deep-learning 
predictions require, and how this varies across different tasks, remains unclear, with 
consequences for performance and computational cost. We study this systematically across 
seven clinical and demographic tasks in $\sim$16,000 subjects from four National Sleep Research 
Resource cohorts, using a pretrained SleepFM encoder with three sequence heads 
(bidirectional LSTM, Transformer, mean pooling) at six
context lengths (30 s to 240 min). 
Our results distinguish context-sensitive tasks, which demand longer temporal context, 
from those whose performance can be recovered using short contexts and inference-time 
aggregation, without extended modeling. Performance follows power-law scaling, letting 
expensive long-context accuracy be predicted from inexpensive short-context models with 
high fidelity, and clarifying when longer context justifies its cost.}


\maketitle

\section{Introduction}
\label{sec:introduction}

Overnight polysomnography (PSG) simultaneously records physiological
signals spanning cortical activity, cardiac function, eye movements, muscle tone, and
respiratory physiology over six to eight hours of sleep, producing a dense multimodal
time series that reflects the full arc of sleep physiology. Clinicians score these
recordings in 30-s epochs to evaluate sleep architecture, respiratory events, and
other events relevant to diagnosing sleep-related disorders~\cite{nsrr}. Beyond these 
primary uses, PSG carries markers of broader health: epidemiological studies have 
linked sleep duration and architecture to cardiovascular disease~\cite{cappuccio2011}, 
metabolic regulation and body composition~\cite{taheri2004}, cognitive function and 
brain aging~\cite{scullin2015}, and psychiatric conditions such as depression~\cite{hertenstein2019}. 
Machine learning methods, particularly deep neural networks, have
substantially automated PSG analysis, achieving strong performance on sleep staging,
clinical event detection, and disorder diagnosis~\cite{usleep, baker2026, stephansen2018}. 
The duration of the recording, spanning multiple sleep cycles, is nonetheless integral to 
its information content. Yet clinical and epidemiological studies typically reduce it to 
epoch-level summary statistics, and most machine learning models process each 30-s
epoch in isolation.

Any PSG-based prediction model implicitly commits to a temporal context: how many minutes of an overnight 
recording are used for each prediction. This choice determines how much of the night's physiology the 
model can access. It also directly determines the computational and memory requirements of the model, 
since attention-based sequence models scale quadratically with the number of input patches. Choosing a 
default context length based on convention rather than evidence can lead to two problems. 
Over-provisioning a task with more context than it requires wastes compute and memory that could 
otherwise be used to process more subjects or tasks, and may even reduce accuracy when the 
available training data cannot support the added complexity. Under-provisioning, on the other hand, 
can limit the performance of tasks that depend on longer-range information without revealing how 
much could have been gained from a longer context. Despite these consequences, how predictive physiological information is distributed across temporal scales has received little systematic attention outside sleep staging.

Supervised deep learning has largely used fixed, short input windows (typically single 30-s 
epochs or a few consecutive epochs). Only a handful of studies have varied window length 
, all within sleep staging and event detection. SeqSleepNet~\cite{seqsleepnet} 
and later SleepTransformer~\cite{sleeptransformer} modeled sequences of consecutive epochs and 
showed that multi-epoch context substantially improves staging accuracy; 
L-SeqSleepNet~\cite{lseqsleepnet} extended the input sequence to 200 epochs (100 min,
approximating a full sleep cycle) and reported gains that plateaued beyond this length. For electroencephalography (EEG) event detection, 
LookAroundNet~\cite{lookaroundnet} showed that extended look-behind and look-ahead windows 
capture rhythmic structure invisible to short-window models. Where several lengths were 
compared directly, the choice was treated as a tuning hyperparameter rather than an object of study: 
IITNet~\cite{iitnet}, for example, tested sequences of 1--10 epochs and found diminishing 
returns beyond four. 

More recently, foundation models have emerged as a new paradigm for biomedical signal analysis, in which models are pretrained on large and diverse datasets to learn general-purpose representations that can be adapted to a range of downstream tasks. In sleep research, this approach has led to foundation models pretrained on large multichannel PSG corpora, shifting the emphasis from sleep staging toward patient-level clinical prediction. Self-supervised models such as SleepFM~\cite{sleepfm}, OSF~\cite{osf}, SleepMaMi~\cite{sleepmami}, 
and SleepFounder~\cite{sleepfounder} are pretrained on large PSG corpora to learn transferable physiological 
representations, shifting the emphasis from sleep staging toward patient-level clinical prediction. This 
shift has substantially broadened what a single night is expected to reveal: an extended SleepFM, 
pretrained on 585,000 hours of recordings, predicted future risk across 130 clinical conditions from one 
night of sleep~\cite{sleepfm_natmed}, and foundation-model representations have been shown to encode health 
information beyond expert-scored sleep summaries~\cite{foundmod_psg}. Yet this progress has not been 
accompanied by any examination of temporal context: downstream evaluations fix either a short epoch window
or the full-night recording, so the question already raised for staging -- how much of the night is actually
needed -- remains open for the clinical prediction tasks these models now enable.
Supplementary~Table~S-X compares the pretraining/training segment length and
downstream context-handling strategy (epoch-level vs.\ sequence- or night-level
aggregation) across these and other recent sleep deep-learning models.

This gap matters most for patient-level clinical prediction, demographic inference, 
comorbidity screening, and sleep-disorder severity classification, where context-length 
dependence is still unexplored. Intuitively, different tasks should need different amounts 
of context, yet no study has investigated this directly: existing work either processes the 
full night ~\cite{fox2025} regardless of what a task actually needs, or assumes a short epoch is sufficient 
without testing that assumption.

A second open question is whether inference-time aggregation can substitute
for longer training context. Given a recording of total length~$T$, one can train a
model on long context and predict once ($K{=}1$), or train on short context and
aggregate $K$ non-overlapping window predictions via mean-probability or majority
voting, where $K$ ranges from 1 to a subject-specific maximum $K_{\max}$ (the number
of non-overlapping context windows fitting in each recording). 
The product $L \times K$ is the total amount of recording each prediction
draws on, which we call the signal budget, expressed in minutes. This
budget measures signal, not compute, since the same $L \times K$ can be
reached at very different computational cost. Configurations with equal
$L \times K$ lie on an iso-budget contour. Whether these strategies are
interchangeable, or whether a long-context forward pass integrates
information that window averaging cannot recover, remains unanswered.

We explore these two questions using the frozen SleepFM encoder~\cite{sleepfm}
and training three sequence-classification heads -- a bidirectional long
short-term memory (LSTM) network,
a Transformer, and a masked mean-pool baseline -- across seven
clinical and demographic prediction tasks and four independent cohorts from the
National Sleep Research Resource (NSRR), at six context lengths spanning
30~s to 240~min.

The frozen encoder acts as a tokenizer, converting each 5-s patch into a fixed 
embedding without further training. This lets the trainable sequence heads isolate what 
temporal integration over these embeddings contributes as context length grows, independent 
of any change in the encoder itself.
This design isolates four hypotheses, tested in turn for each task. \textbf{H1}: area under the receiver operating characteristic curve (AUROC) rises with 
context length and saturates at a task-specific threshold $L^*$. \textbf{H2}: for a model trained 
at a fixed $L$, AUROC saturates after aggregating only a small number of inference windows $K$. 
\textbf{H3}: temporal sequence heads (LSTM, Transformer) outperform the non-temporal MeanPool baseline 
at long context but not short. \textbf{H4}: at an equal total budget ($L \times K$ held constant), 
AUROC depends only on the total budget, not on how it is split between context length and 
aggregation count. Results work through H1--H4 in turn; full experimental formalizations are in 
the Methods.

A further question follows from how expensive this kind of study is to run: can we predict 
performance at the longest, most expensive context lengths just from cheaper, shorter runs, 
instead of training the full sweep? In large language model research, task performance often 
follows a predictable pattern with training compute and context length, so expensive runs can 
sometimes be predicted from cheaper ones rather than trained outright~\cite{chinchilla,montgomery2025}. 
This kind of scaling behavior is starting to be studied in other clinical data, such as 
electronic health records~\cite{ehrscaling}. However, whether an analogous relationship holds 
when the axis is temporal context rather than model or dataset size is, to our 
knowledge, untested for physiological or clinical prediction models.

This work makes four contributions. 
First, a systematic, multi-cohort characterization of how
much temporal context each prediction task requires, establishing a cost-performance frontier
for deploying these models in practice. 
Second, an iso-budget analysis quantifying when inference-time aggregation of short windows 
can substitute for long-context training at a matched budget, and when it structurally cannot. 
This directly informs deployment decisions under compute or recording-duration constraints.
Third, an early test of whether scaling-law-style extrapolation, adapted from large 
language model research, transfers to this setting: specifically, whether performance at the 
most expensive context lengths can be predicted from cheaper ones, and how reliably. 
Fourth, a modality ablation linking each task's temporal requirements to 
the physiological signal group it depends on: brain, respiratory, cardiac, or muscle.


\section{Results}
\label{sec:results}

\begin{figure}[!t]
  \centering
  \includegraphics[width=0.65\columnwidth]{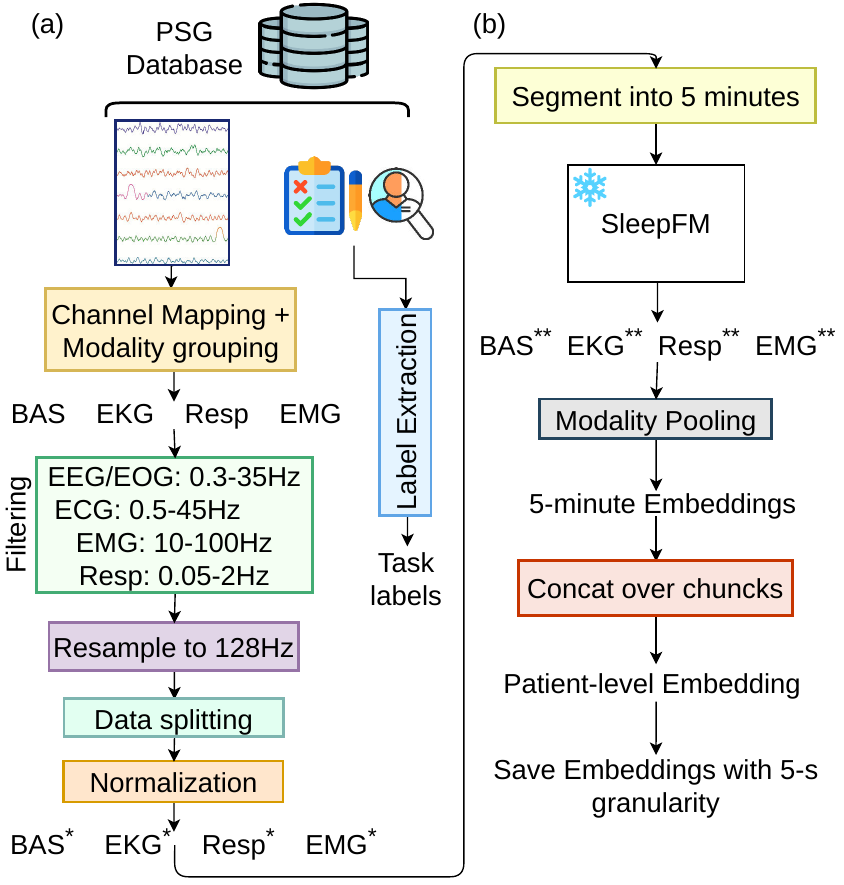}
  \caption{Preprocessing and SleepFM embedding extraction pipeline.
\textbf{(a)} End-to-end signal preprocessing stages applied uniformly
across all four cohorts: channel harmonization, filtering, resampling,
and normalization.
\textbf{(b)} Embedding extraction: preprocessed signals enter the frozen
SleepFM encoder per modality, yielding per-patch embeddings stored as a
subject-level $[T,\,4,\,128]$ array.
PSG: polysomnography; BAS: brain activity signal group (EEG and EOG);
RESP: respiratory channels; EKG: cardiac channels (electrocardiography, ECG);
EMG: electromyography; EOG: electrooculography.}
  \label{fig:preprocessing}
\end{figure}

\subsection{Study overview}
\label{sec:overview}

Four cohorts from the National Sleep Research Resource (NSRR)~\cite{nsrr} were
used: the Sleep Heart Health Study (SHHS)~\cite{shhs, shhs_data}, the Osteoporotic Fractures
in Men Sleep Study (MrOS)~\cite{mros}, the Apnea Positive Pressure Long-term
Efficacy Study (APPLES)~\cite{apples}, and the Stanford Technology Analytics and
Genomics in Sleep study (STAGES)~\cite{stages, stages_data}, comprising approximately 16,000
overnight PSG recordings from adult participants across community and clinic
settings (Methods, \nameref{sec:datasets}).
Seven prediction tasks were evaluated, covering binary and multi-class labels
derived from clinical instruments and PSG-derived indices
(Methods, \nameref{sec:tasks}).
Five tasks constitute the primary analysis: sleep efficiency, sex
classification (hereafter sex), apnea detection (moderate-to-severe sleep
apnea by apnea--hypopnea index (AHI) threshold; hereafter apnea),
age-group prediction (hereafter age), and body mass index (BMI)
classification (hereafter BMI).
Obstructive sleep apnea (OSA) severity, a secondary task discriminating
disease severity among diagnosed OSA patients (hereafter OSA), and
depression screening (hereafter depression) are the secondary
tasks, run on smaller available cohorts ($N_{\text{test}} < 250$) whose
results should be interpreted with corresponding caution.
Six additional targets, Pittsburgh Sleep Quality Index (PSQI) score, daytime 
sleepiness, cardiovascular disease history, insomnia, anxiety, and subjective 
morning restedness, were also screened. These targets did not show reliable 
predictive performance or a meaningful context-length trend with the available 
datasets and SleepFM representations and were therefore not carried forward 
into the primary analysis (Supplementary~Section~S-VII.B).

Raw PSG signals were preprocessed uniformly across all cohorts via channel
harmonization, bandpass filtering, resampling to 128~Hz, and z-score
normalization (Figure~\ref{fig:preprocessing}a;
Methods, \nameref{sec:preprocessing}).
Preprocessed signals were then passed to a frozen SleepFM foundation model
encoder, which maps each 5-s multichannel patch to a 512-dimensional
embedding (Figure~\ref{fig:preprocessing}b; Supplementary~Figure~S-1;
Methods, \nameref{sec:sleepfm_encoder}).
Three lightweight sequence classification heads (LSTM, Transformer, MeanPool;
architectures in Supplementary~Figure~S-2)
were trained on top of the frozen encoder at six context lengths
($L \in \{30$~s, 10~min, 40~min, 80~min, 120~min, 240~min$\}$), with subjects partitioned
70/15/15 into training, validation, and test sets, held fixed across all
conditions (Methods, \nameref{sec:preprocessing}).
At inference, predictions are aggregated across $K$ non-overlapping windows
($K$ swept from 1 to a subject-specific maximum $K_{\max}$;
Methods, \nameref{sec:evaluation}).
Full descriptions of the cohorts, signal preprocessing pipeline, model
architectures, training configuration, and experimental design are provided
in the Methods section.

In the following sections, we work through H1–H4 in turn, followed by secondary analyses. 
Unless otherwise stated, all primary results use the Transformer head on the 
reduced-channel configuration (see Methods for channel details).

\subsection{Context-length saturation is task-specific}
\label{sec:results_saturation}

Longer context improved performance across all five primary tasks (H1): AUROC 
increased with $L$ in every case, though the gain size and the 
saturation point — $L^*$, defined as the smallest $L$ within 0.005
AUROC of peak (Methods equation~\eqref{eq:lstar}) — varied substantially across tasks 
(Supplementary~Figure~S-3; Tables~\ref{tab:sweep} and~\ref{tab:saturation}).

Table~\ref{tab:sweep} shows AUROC at every combination of training
context~$L$ and inference aggregation~$K$ ($K{=}1$, $K{=}5$, $K{=}K_{\max}$)
for all seven tasks, with each task's saturation context~$L^*$ marked in
bold. Table~\ref{tab:saturation} condenses this into a direct comparison
between the 30-s baseline and the saturation context, making both the
context gain (H1) and the aggregation gain (H2) readable at a glance.
Supplementary~Figure~S-4 translates the same results into a clinical
threshold map, showing the minimum context length each task needs to
first exceed a given AUROC target.

Context sensitivity varied more than fourfold across the five primary
tasks (all figures below at $K{=}K_{\max}$). Sleep efficiency depended on
context most strongly of any task: AUROC rose from 0.707 at 30~s to
0.831 at 240~min ($\Delta = {+}0.124$), still climbing at the longest
context evaluated, with no sign of saturation. Apnea showed the
second-largest gain ($\Delta = {+}0.103$, saturating at $L^*{=}120$~min),
followed by sex ($\Delta = {+}0.079$, $L^*{=}240$~min) and
age ($\Delta = {+}0.048$, $L^*{=}120$~min). BMI
classification sat at the opposite extreme, gaining only
$\Delta = {+}0.030$ across the entire sweep ($L^*{=}240$~min nominally,
though the gain is negligible), demonstrating that not every clinical
label requires long temporal context. The LSTM head shows the same
ranking with consistently smaller gains (Supplementary~Tables~S-XII,
S-XIII, and~S-XIV).

\begin{table}[!t]
 \caption{Full context-length sweep (Transformer, reduced-channel).
 AUROC: area under the receiver operating characteristic curve; $L$: training
 context length; $K$: number of non-overlapping windows aggregated per subject
 at inference.
 \textbf{Bold}: saturation context~$L^*$.
 $K_{\max}$ at each context shown in parentheses (approximate);
 --- denotes that no subject in the cohort reaches $K{=}5$ windows at that
 context. Where shown alongside a small parenthetical $K_{\max}$, $K{=}5$ is
 close to $K{=}K_{\max}$ because most subjects are capped below 5 windows.
 $\dagger$: small test sets ($N{<}250$).
 $\Delta$: AUROC gain from 30~s to $L^*$ at $K{=}K_{\max}$.}
 \label{tab:sweep}
 \centering
 \footnotesize
 \setlength{\tabcolsep}{3pt}
 \begin{tabular}{ll@{\hskip8pt}*{6}{>{\centering\arraybackslash}p{32pt}}}
   \toprule
   & & \multicolumn{6}{c}{AUROC at training context length~$L$} \\
   \cmidrule(lr){3-8}
   Task & $K$ & 30~s & 10~min & 40~min & 80~min & 120~min & 240~min \\
   & ($K_{\max}{\approx}$) &
     (1062) & (53) & (13) &
     (6) & (4) & (2) \\
   \midrule
   Sleep efficiency
     & 1           & 0.653 & 0.646 & 0.659 & 0.690 & 0.716 & 0.768 \\
     & 5           & 0.692 & 0.701 & 0.746 & 0.788 & 0.814 & 0.831 \\
     & $K_{\max}$  & 0.707 & 0.711 & 0.760 & 0.796 & 0.815 & \textbf{0.831} \\
   \addlinespace
   Apnea detection
     & 1           & 0.602 & 0.630 & 0.656 & 0.705 & 0.740 & 0.810 \\
     & 5           & 0.735 & 0.767 & 0.812 & 0.840 & 0.856 & ---   \\
     & $K_{\max}$  & 0.753 & 0.793 & 0.825 & 0.847 & \textbf{0.857} & 0.854 \\
   \addlinespace
   Sex classification
     & 1           & 0.695 & 0.741 & 0.782 & 0.800 & 0.849 & 0.898 \\
     & 5           & 0.815 & 0.840 & 0.866 & 0.893 & 0.905 & ---   \\
     & $K_{\max}$  & 0.832 & 0.851 & 0.872 & 0.897 & 0.905 & \textbf{0.910} \\
   \addlinespace
   Age-group prediction
     & 1           & 0.799 & 0.823 & 0.835 & 0.856 & 0.874 & 0.890 \\
     & 5           & 0.840 & 0.860 & 0.875 & 0.897 & 0.902 & ---   \\
     & $K_{\max}$  & 0.854 & 0.870 & 0.877 & 0.900 & \textbf{0.902} & 0.905 \\
   \addlinespace
   BMI (obese)
     & 1           & 0.670 & 0.679 & 0.714 & 0.721 & 0.730 & 0.758 \\
     & 5           & 0.730 & 0.737 & 0.749 & 0.767 & 0.765 & ---   \\
     & $K_{\max}$  & 0.747 & 0.755 & 0.755 & 0.769 & 0.766 & \textbf{0.777} \\
   \midrule
   OSA severity$^\dagger$
     & 1           & 0.599 & 0.627 & 0.747 & 0.790 & 0.782 & 0.848 \\
     & 5           & 0.752 & 0.802 & 0.823 & 0.892 & 0.856 & ---   \\
     & $K_{\max}$  & 0.789 & 0.804 & 0.853 & \textbf{0.888} & 0.856 & 0.861 \\
   \addlinespace
   Depression screening$^\dagger$
     & 1           & 0.797 & 0.765 & 0.773 & 0.766 & 0.766 & 0.750 \\
     & 5           & 0.776 & 0.746 & 0.749 & 0.748 & 0.754 & ---   \\
     & $K_{\max}$  & \textbf{0.756} & 0.739 & 0.750 & 0.749 & 0.754 & 0.746 \\
   \bottomrule
   \multicolumn{8}{p{\linewidth}}{\footnotesize
   $L^*$ identified from the $K{=}K_{\max}$ row.
   $K_{\max}{=}\lfloor T/N \rfloor$ varies per subject.
   See Supplementary~Tables~S-XII and~S-XIII for the LSTM counterpart.}
 \end{tabular}
\end{table}

Among the smaller-cohort secondary tasks, depression
($N_{\text{test}} = 229$) showed no context benefit for the Transformer:
AUROC actually decreased monotonically beyond 30~s ($L^*{=}30$~s,
$\Delta = {+}0.000$), while the LSTM showed a small, non-monotonic peak at
10~min. Both patterns are most likely explained by sampling variability
in a small test set rather than a genuine effect. OSA
classification, by contrast, did benefit from longer context, saturating
at $L^*{=}80$~min for the Transformer (0.888, $\Delta = {+}0.098$) and
$L^*{=}40$~min for the LSTM; though this result, too, should be read
cautiously given its small test set ($N_{\text{test}} = 161$).

To confirm these gains reflect real effects rather than sampling noise, we
computed 95\% bootstrap confidence intervals for AUROC at each task's
saturation context (Supplementary~Table~S-XV; Methods,
\nameref{sec:evaluation}). For the large-test-set primary tasks, intervals
were narrow, confirming the observed gains are not sampling artifacts. Sex
classification at 240~min, for example, spanned just [0.894, 0.925]. For
the small-test-set secondary tasks, intervals were substantially wider
(${\sim}0.18$–$0.20$ AUROC units), so individual point estimates carry more uncertainty. Balanced accuracy at the
validation-optimized threshold and standard accuracy for all binary tasks
and heads are provided in the same supplementary table.

As a robustness check, we verified that each task's saturation pattern
held when the pooled model's test predictions were examined separately
within each contributing cohort (Supplementary~Section~S-IX;
Supplementary~Table~S-VIII; Supplementary~Figure~S-5). The qualitative
curve \emph{shape} was consistent across cohorts spanning a
${\sim}7.5\times$ size range for four of the five multi-cohort tasks, even
though absolute AUROC varied between cohorts (for example, APPLES apnea
ran 6--9 points above SHHS throughout, at the same rise-then-plateau
shape). Sleep efficiency was the only exception, and even there the
divergence was confined to a single cohort: SHHS and APPLES both continued
rising through 240~min, matching the pooled no-saturation pattern, while
MrOS alone plateaued by 120~min.
Predicted probabilities were also flat across window position within the
night at 30~s context, where the many windows per subject make this
measurable, giving no evidence of a within-night positional shortcut
(Supplementary~Figure~S-6).

H1 is confirmed: context length is a primary performance driver. Age and apnea plateau by 120 min. Sleep efficiency and sex are still rising at 240 min, the longest context tested, so their true saturation point may lie beyond what we could test here. BMI formally reaches $L^*=240$~min but with a negligible gain throughout. We next examine how quickly performance
saturates with the number of inference windows at a fixed~$L$ (H2).

\subsection{Inference aggregation saturates within a few windows}
\label{sec:results_kagg}

\begin{figure*}[!t]
  \centering
  \includegraphics[width=\textwidth]{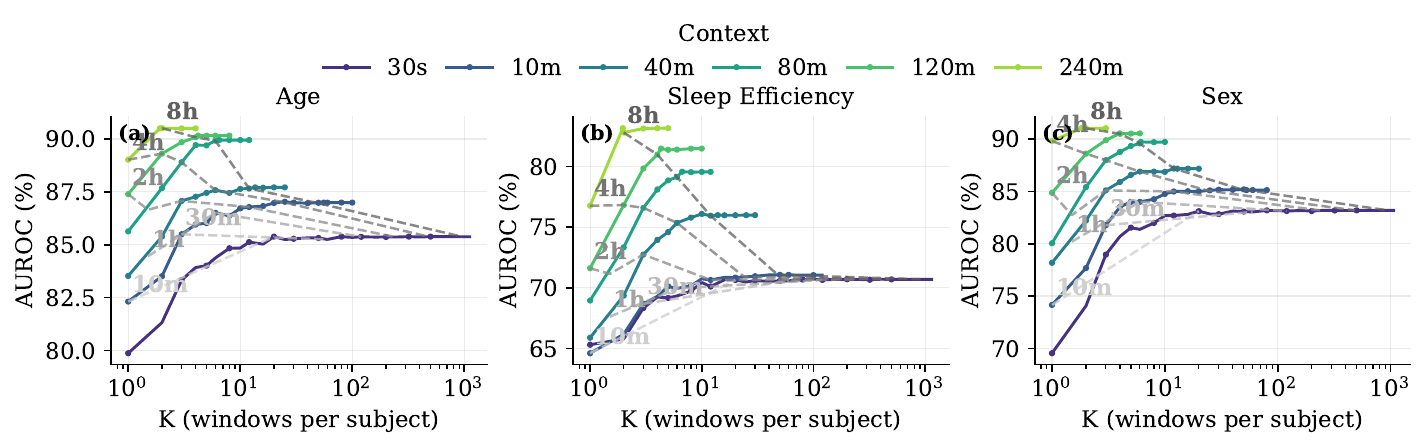}
  \caption{AUROC vs inference window count~$K$ per subject (Transformer,
  reduced-channel).
  Each line is a different training context~$L$; dashed iso-budget lines connect
  configurations with equal total budget $L \times K$ (minutes).
  \textbf{(a)}~Age: context and aggregation become interchangeable at long
  $L$, with curves for $L \geq 80$~min converging near the ceiling.
  \textbf{(b)}~Sleep efficiency: context is irreplaceable; curves stay
  separated at every $K$, so short-context aggregation never reaches a
  longer context's ceiling.
  \textbf{(c)}~Sex: the window count needed to saturate falls sharply with
  $L$, from ${\sim}1000$ at 30~s to just 2 at 240~min.
  Supplementary~Figure~S-7 shows all five main tasks.}
  \label{fig:kvsk}
\end{figure*}

Inference aggregation saturates after a small number of windows (H2).
Figure~\ref{fig:kvsk} shows AUROC versus inference window count~$K$ for
three representative tasks chosen to illustrate distinct saturation
behaviors (Supplementary~Figure~S-7 extends this to all five primary
tasks).

The three panels of Figure~\ref{fig:kvsk} reveal three qualitatively
different regimes. For age prediction (panel~a), context length and
inference aggregation become interchangeable once the context is long
enough: curves for $L \in \{80, 120, 240\}$~min converge tightly at
$K_{\max}$ (AUROC 0.900–0.905). The shorter contexts ($\leq$40~min) 
plateau below this ceiling (0.85–0.88 at $K_{\max}$) and cannot be 
traded off in the same way. Sleep
efficiency (panel~b) shows the opposite, context-irreplaceable regime:
the curves stay separated, each context reaching a higher ceiling than
aggregation at a shorter one can match, though the two shortest, 30~s and
10~min, are an exception and plateau together.
Sex (panel~c) shows a third regime: the number of windows
needed to saturate shrinks dramatically as context grows, from roughly
$K \approx 1000$ at 30~s to just $K = 2$ at 240~min, reflecting how a
longer context captures more discriminative signal per window.

Table~\ref{tab:saturation} provides a compact cross-task summary: at each
task's saturation context~$L^*$, the gap between $K{=}1$ and $K{=}K_{\max}$
closes within a few windows. Where more than five windows fit
(40--80~min), five already recover over 99\% of the full-night
($K{=}K_{\max}$) AUROC; at the longest contexts (120--240~min), only two
to four windows fit in a night, and those few are themselves already at
saturation. H2 is confirmed: a handful of inference windows is
practically sufficient at any $L \geq 40$~min.

\begin{table}[!ht]
 \caption{Saturation and aggregation (Transformer, reduced-channel).
 \textbf{Left}: AUROC at 30-s context for $K{=}1$, 5, $K_{\max}$.
 \textbf{Right}: same at each task's saturation context~$L^*$.
 Context gain (H1): same-$K$ column, left$\to$right.
 Aggregation gain (H2): $K{=}1 \to 5 \to K_{\max}$ within the right block.
 $\Delta$: AUROC at $L^*$,$K_{\max}$ minus AUROC at 30~s,$K_{\max}$.
 ---: no subject reaches $K{=}5$ windows at this $L^*$ (unavailable).
 $\dagger$: small test sets ($N{<}250$). Tasks sorted by $\Delta$ descending:
 sleep efficiency gains the most from longer context 
 and depression the least, spanning the full range of
 context sensitivity observed across tasks.}
 \label{tab:saturation}
 \centering
 \footnotesize
 \setlength{\tabcolsep}{3pt}
 \begin{tabular}{l@{\hskip8pt}ccc@{\hskip8pt}rc@{\hskip8pt}cccc}
   \toprule
   & \multicolumn{3}{c}{At 30-s context} &
     \multicolumn{2}{c}{Saturation} &
     \multicolumn{3}{c}{At $L^*$} & \\
   \cmidrule(lr){2-4}\cmidrule(lr){5-6}\cmidrule(lr){7-9}
   Task &
     $K{=}1$ & $K{=}5$ & $K_{\max}$ &
     $L^*$ & $K_{\max}$ &
     $K{=}1$ & $K{=}5$ & $K_{\max}$ & $\Delta$ \\
   \midrule
   Sleep efficiency        & 0.653 & 0.692 & 0.707 & 240~min &  2 & 0.768 & 0.831 & 0.831 & $+$0.124 \\
   Apnea detection   & 0.602 & 0.735 & 0.753 & 120~min &  4 & 0.740 & 0.856 & 0.857 & $+$0.103 \\
   Sex classification & 0.695 & 0.815 & 0.832 & 240~min &  2 & 0.898 & ---   & 0.910 & $+$0.079 \\
   Age-group prediction & 0.799 & 0.840 & 0.854 & 120~min &  4 & 0.874 & 0.902 & 0.902 & $+$0.048 \\
   BMI (obese)       & 0.670 & 0.730 & 0.747 & 240~min &  2 & 0.758 & ---   & 0.777 & $+$0.030 \\
   \midrule
   OSA severity$^\dagger$ & 0.599 & 0.752 & 0.789 & 80~min &   6 & 0.790 & 0.892 & 0.888 & $+$0.098 \\
   Depression screening$^\dagger$ & 0.797 & 0.776 & 0.756 & 30~s & 996 & 0.797 & 0.776 & 0.756 & $+$0.000 \\
   \bottomrule
   \multicolumn{10}{p{0.80\linewidth}}{\footnotesize
     See Supplementary~Tables~S-XII and~S-XIII for the LSTM counterpart.}
 \end{tabular}
\end{table}

At short contexts, aggregation helps only up to a ceiling set by the
context length itself, so it cannot recover the benefit of training on a
longer context. For sex, maximal aggregation at 30~s
(0.832 at $K{=}K_{\max}$) still falls below the 0.893 reached at 80~min
with only five windows (Supplementary~Table~S-V provides the full
$K$-grid; Supplementary~Table~S-IV compares mean-probability and
majority-vote aggregation for all tasks). Whether closing this gap by
training on a longer context is worth the added cost is quantified later,
in H4. With a few aggregation windows established as sufficient, the next
question is whether the sequence-head architecture changes how much
discriminative signal each context window yields (H3).

Extended Data Figure~\ref{fig:extkagg} repeats the $K$-aggregation
analysis with both sequence heads rather than the Transformer alone,
testing whether the regimes above hold for the LSTM as well. It shows the
three tasks whose two-head behavior is most distinct: sex
and sleep efficiency, carried over from the main figure, and apnea
detection, whose head difference appears only once both heads are
compared. In sex, the number of windows needed to saturate
shrinks as context grows for both heads, and the Transformer additionally
leads the LSTM at every $K$. In sleep efficiency, the context-irreplaceable
pattern also holds for both heads: even aggregating to $K_{\max}$ at a
short context still falls well short of a longer context, for either the
LSTM or the Transformer. Apnea reveals what a single-head figure
cannot: the two heads are nearly tied at $K{=}1$ (LSTM 0.645, Transformer
0.656) but the Transformer pulls progressively ahead as more windows are
aggregated, reaching a $+0.033$ lead by $K_{\max}$ (0.792 vs.\ 0.825).
Supplementary Figure~S-8 shows the remaining tasks (age, BMI, OSA),
whose patterns are close to the three mentioned tasks.

\subsection{Longer context widens the sequence-head advantage}
\label{sec:results_heads}

Sequence modeling increasingly outperformed mean-pooling as context
grew, but only for tasks that benefited from longer context in the first
place (H3). The reason is architectural: mean-pooling averages the
per-window embeddings and discards their temporal arrangement, whereas the
LSTM and Transformer can model how the signal is distributed across the
recording. For a task whose signal lives in that temporal structure, this
advantage grows as the context lengthens; for a task where it does not,
mean-pooling is already good enough and the added complexity buys little.
To test this, we compared all three heads (LSTM, Transformer, and MeanPool) 
across all six context lengths and every task. Table~\ref{tab:heads} 
shows this comparison, with each head's own saturation context marked in 
the $L$ column.

For context-sensitive tasks, the Transformer's edge over MeanPool grew
monotonically with context length, from a small margin at 30~s to as much
as $+0.093$ AUROC at saturation for apnea, with sex close
behind and sleep efficiency somewhat lower ($+0.071$). The LSTM showed the same growth pattern,
confirming this is a property of temporal modeling in general, not of one
head. BMI is the clear counterexample: the Transformer's advantage over
MeanPool never exceeded $+0.031$ AUROC at any context length. With almost
no context-driven gain to capture in the first place ($\Delta = {+}0.030$
across the full sweep), there is no temporal structure for a sequence
model to exploit, so mean-pooling already captures nearly all the
signal.

Between the two sequence heads, the Transformer further outperformed the
LSTM at long context, by as much as $+0.053$ AUROC for sex at its
saturation point, reflecting how the two handle long-range: self-attention
connects any two patches directly, while the LSTM propagates information
step by step and can lose long-range dependencies as the sequence grows.
This edge is context-dependent, and at short contexts it even reversed:
the LSTM matched or exceeded the Transformer for BMI, apnea, and age at
30~s, again for BMI and age at 40~min, and for sleep efficiency at 10~min,
because there is little long-range structure for attention to exploit yet.
Sex is the only task where the Transformer led at every
context. The Transformer's advantage over the LSTM was not a fixed gap
present from 30~s onward. It emerged and increased only as context grew.

The two small-cohort secondary tasks mirrored the same split seen among
the primary tasks. OSA behaved like the context-sensitive tasks:
MeanPool was slightly ahead at short contexts, but the Transformer
overtook it from 40~min on and led by $+0.047$ at 80~min. It is consistent with
longer respiratory patterns in the signal that short windows miss.
Depression behaved like BMI, showing no consistent advantage for either
sequence head at any context, its signal already captured in short-window
statistics (Supplementary~Table~S-XVI).

\begin{table}[!t]
  \caption{Head comparison across all context lengths~$L$ with their corresponding AUROC ($K{=}K_{\max}$,
  reduced-channel).
  Saturation context~$L^*$ markers in the $L$ column:
  $^\ast$\ for LSTM head and $^\dagger$\ for Transformer head.
  Adv.\ =\ Transformer\,$-$\,MeanPool at $K{=}K_{\max}$.
  The Transformer's advantage over MeanPool grows with $L$ for
  context-sensitive tasks (up to $+$0.093 for apnea) but stays small for
  BMI ($\leq+$0.031 at every context), showing this dominance is
  task-specific rather than uniform.}
  \label{tab:heads}
  \centering
  \small
  \setlength{\tabcolsep}{2pt}
  \begin{tabular}{llcccr}
    \toprule
    Task & $L$ & LSTM & Transformer & MeanPool & Adv. \\
    \midrule
        Sleep efficiency
      & 30~s    & 0.697 & 0.707 & 0.694 & $+$0.013 \\
      & 10~min  & 0.717 & 0.711 & 0.701 & $+$0.010 \\
      & 40~min  & 0.731 & 0.760 & 0.712 & $+$0.048 \\
      & 80~min  & 0.759 & 0.796 & 0.739 & $+$0.057 \\
      & 120~min & 0.778 & 0.815 & 0.749 & $+$0.066 \\
      & 240~min$^{\ast\dagger}$ & 0.788 & 0.831 & 0.760 & $+$0.071 \\
    \addlinespace
        Apnea detection
      & 30~s    & 0.758 & 0.753 & 0.725 & $+$0.028 \\
      & 10~min  & 0.774 & 0.793 & 0.734 & $+$0.059 \\
      & 40~min  & 0.792 & 0.825 & 0.750 & $+$0.075 \\
      & 80~min  & 0.821 & 0.847 & 0.757 & $+$0.090 \\
      & 120~min$^{\ast\dagger}$ & 0.832 & 0.857 & 0.764 & $+$0.093 \\
      & 240~min & 0.827 & 0.854 & 0.765 & $+$0.089 \\
    \addlinespace
      Sex classification
      & 30~s    & 0.825 & 0.832 & 0.780 & $+$0.052 \\
      & 10~min  & 0.850 & 0.851 & 0.794 & $+$0.057 \\
      & 40~min  & 0.845 & 0.872 & 0.804 & $+$0.068 \\
      & 80~min  & 0.861 & 0.897 & 0.812 & $+$0.085 \\
      & 120~min$^{\ast}$ & 0.872 & 0.905 & 0.815 & $+$0.090 \\
      & 240~min$^{\dagger}$ & 0.857 & 0.910 & 0.818 & $+$0.092 \\
    \addlinespace
    Age-group prediction
      & 30~s    & 0.865 & 0.854 & 0.819 & $+$0.035 \\
      & 10~min  & 0.870 & 0.870 & 0.831 & $+$0.039 \\
      & 40~min  & 0.887 & 0.877 & 0.841 & $+$0.036 \\
      & 80~min  & 0.890 & 0.900 & 0.843 & $+$0.056 \\
      & 120~min$^{\ast\dagger}$ & 0.893 & 0.902 & 0.846 & $+$0.055 \\
      & 240~min & 0.885 & 0.905 & 0.850 & $+$0.055 \\
    \addlinespace
    BMI (obese)
      & 30~s    & 0.760 & 0.747 & 0.729 & $+$0.018 \\
      & 10~min$^{\ast}$  & 0.762 & 0.755 & 0.734 & $+$0.021 \\
      & 40~min  & 0.756 & 0.755 & 0.739 & $+$0.016 \\
      & 80~min  & 0.767 & 0.769 & 0.744 & $+$0.025 \\
      & 120~min & 0.756 & 0.766 & 0.745 & $+$0.021 \\
      & 240~min$^{\dagger}$ & 0.748 & 0.777 & 0.746 & $+$0.031 \\
    \bottomrule
  \end{tabular}
\end{table}

Extended Data Figure~\ref{fig:extcompute} confirms this architecture
ranking is not an artifact of a single context length. For two tasks with
a strong and persistent Transformer advantage, sex and sleep efficiency,
it plots test AUROC against total training compute, measured in floating-point
operations (FLOPs) as
defined in Methods, \nameref{sec:heads}, with a power-law fit per head. The head ordering
held across each head's compute range in both cases. For sex, the
Transformer reached 89.2\% AUROC at its highest compute, against 84.1\%
for the LSTM and 80.4\% for MeanPool; for sleep efficiency, the same
ordering held at 80.0\%, 76.6\%, and 74.0\%, with the Transformer's AUROC
rising most steeply with compute, as expected for the most
context-sensitive task.

This accuracy gap comes with a large cost difference. MeanPool's per-step
training cost scales only with the input embedding dimension, while the
LSTM and Transformer additionally pay for their hidden-state dimension
and, for the Transformer, the feedforward block and self-attention score
computation. At matched context length, MeanPool needs roughly
$1280\times$ less compute per step than the LSTM, and at least
$512\times$ less than the Transformer. This gap widens further with
context length as the Transformer's quadratic self-attention term comes
to dominate. Because the heads occupy different compute ranges, the figure
compares each within its own range rather than at matched compute, so it
is not a per-FLOP efficiency comparison. Supplementary~Figure~S-9 shows
the four remaining tasks, age, BMI, apnea, and OSA, where a similar 
pattern holds with smaller head separation. The lower cost of Mean-pool is 
why it stays competitive for tasks
like BMI, where the extra accuracy a heavier architecture acheives is small.
This previews the resource trade-off the next section quantifies
directly: whether the accuracy gained from a more expensive head, or a
longer context, is actually worth what it costs.

\subsection{Iso-budget analysis: context versus aggregation}
\label{sec:results_isocompute}

With aggregation adding little beyond a few inference windows (H2) and
temporal heads extracting more signal per window than simple averaging
(H3), a practical resource-allocation question follows: given a fixed
amount of overnight signal, is it better to train a longer-context model
that aggregates fewer windows, or a shorter-context model that aggregates
more? This fixed amount is the signal budget, context length $L$
times the number of aggregation windows $K$, a total recording time in
minutes rather than a measure of compute. At a fixed budget, the best
split between context and aggregation depended on both the budget and the
task (H4). We examined this in two steps: first, the full
context-by-aggregation grid shows where each strategy wins. Second, the
Pareto frontier analysis identifies the minimum budget each task needs.

\subsubsection{The best way to spend a fixed signal budget is task-specific}

\begin{figure}[!t]
  \centering
  \includegraphics[width=0.8\columnwidth]{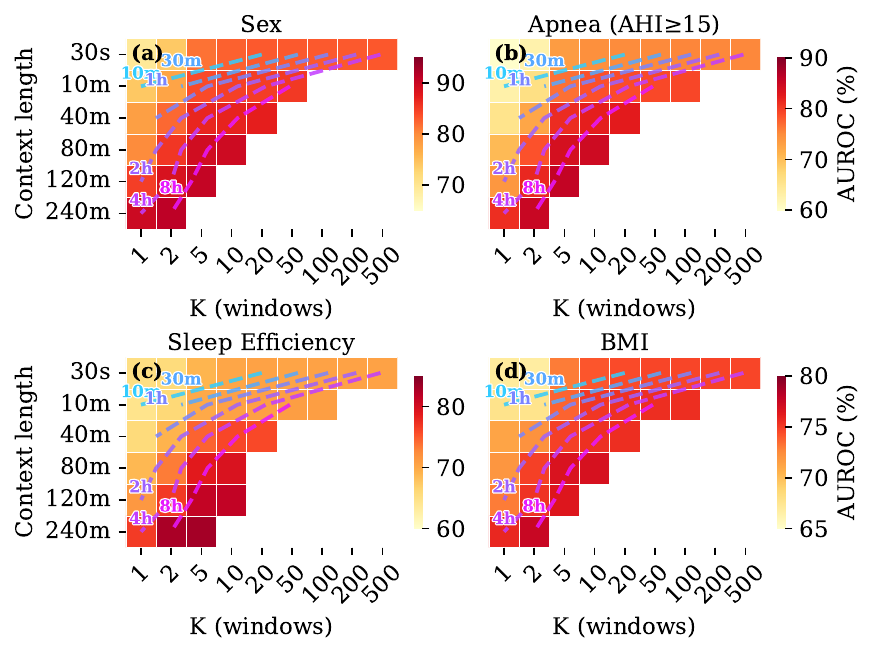}
  \caption{Iso-budget heatmap for four representative tasks (Transformer,
  reduced-channel). Each cell: test AUROC at training context~$L$ (rows) with
  $K$ inference windows (columns). Dashed iso-budget contours
  ($L \times K{=}$const., in minutes).
  \textbf{(a)}~Sex: longest $L$ dominates at $\geq$240~min.
  \textbf{(b)}~Apnea: moderate $L{=}80$~min optimal.
  \textbf{(c)}~Sleep efficiency: short-context ceiling ($\approx$0.71);
  long context required for gains.
  \textbf{(d)}~BMI: near-flat (context-insensitive).
  Supplementary~Figure~S-10 shows the additional tasks.
  See Table~\ref{tab:isocompute} for explicit budget-level comparisons.}
  \label{fig:heatmap}
\end{figure}

Figure~\ref{fig:heatmap} shows AUROC across the full $(L, K)$ grid for four
representative tasks, with context length $L$ down the rows, window count $K$ across the
columns, and each cell colored by AUROC. Configurations on the same dashed
diagonal share a signal budget, so reading along one contour shows how
AUROC changes when a fixed budget is spent on longer context rather than on
more aggregation. Along the small-budget contours ($L \times K \leq
80$~min), AUROC peaked at short context with many windows, where aggregating
short windows matched or exceeded a single longer one. Along the
large-budget contours ($L \times K \geq 240$~min), the best configuration
depended on the task. Therefore, AUROC at a fixed budget does not
depend on the total budget alone but also on how it is split. 
This proved a partial rejection of H4. 
Table~\ref{tab:isocompute} lists the exact best AUROC and its optimal
$(L, K)$ at every budget for all five main tasks.

The optimal way to spend the budget divides the tasks into three groups. Sex
and age favoured the longest affordable context at high budgets: at the
240-min budget, sex reached AUROC~0.898 with a single 240-min window, well
above the 0.851 the 120-min budget reached with three 40-min windows, so
the gain came from spending a larger budget on one longer window rather
than on more aggregation. Apnea and sleep efficiency instead favoured a
moderate-to-long context combined with several windows: apnea's best
strategy at the 240-min budget was three 80-min windows (0.822), beating
both a shorter, more-aggregated alternative and a single 240-min window,
and it still favoured multiple windows at the largest budget tested, so its
crossover to a single long window lies beyond 480~min. Sleep efficiency's
short-context aggregation saturated at a hard ceiling near 0.707 that only
a genuinely longer training context could break past. BMI gained little
from either lever, staying between 0.747 and 0.775 across every budget,
consistent with its context-insensitivity established above.
Supplementary~Figure~S-10 gives the heatmaps for the tasks
Figure~\ref{fig:heatmap} omits. Age showed the similar long-context dominance
as sex, while the two secondary tasks diverged. Depression was near-flat
across the grid and the highest performance values for each length 
achieved with one inference window. OSA was weak at the shortest 
context but rose sharply by 40--80~min.

\begin{table*}[!t]
  \caption{Iso-budget comparison: best AUROC and optimal $(L,\,K)$ at each total
  inference budget ($L{\times}K$ minutes) for five tasks (Transformer,
  reduced-channel). Each cell shows the best AUROC and the $(L,\,K)$
  configuration achieving it.
  For every task, the optimal split shifts from short context aggregated
  over many windows at small budgets (e.g., 30~s/$K{=}80$--160 for sleep
  efficiency and BMI at 40--80~min) toward longer context aggregated over
  few windows at the largest budget tested ($K{=}1$--4 by 480~min).}
  \label{tab:isocompute}
  \centering
  \resizebox{\linewidth}{!}{%
  \footnotesize
  \setlength{\tabcolsep}{3pt}
  \begin{tabular}{l *{10}{c}}
    \toprule
    & \multicolumn{2}{c}{Sex classification}
    & \multicolumn{2}{c}{Apnea detection}
    & \multicolumn{2}{c}{Sleep efficiency}
    & \multicolumn{2}{c}{Age-group prediction}
    & \multicolumn{2}{c}{BMI (obese)} \\
    \cmidrule(lr){2-3}\cmidrule(lr){4-5}\cmidrule(lr){6-7}
    \cmidrule(lr){8-9}\cmidrule(lr){10-11}
    Budget
      & AUROC & Best $(L,K)$
      & AUROC & Best $(L,K)$
      & AUROC & Best $(L,K)$
      & AUROC & Best $(L,K)$
      & AUROC & Best $(L,K)$ \\
    \midrule
    \phantom{0}40~min
      & 0.835 & 10~min/$K{=}4$
      & 0.762 & 10~min/$K{=}4$
      & 0.707 & 30~s/$K{=}80$
      & 0.860 & 10~min/$K{=}4$
      & 0.747 & 30~s/$K{=}80$ \\
    \phantom{0}80~min
      & 0.842 & 10~min/$K{=}8$
      & 0.775 & 10~min/$K{=}8$
      & 0.707 & 30~s/$K{=}160$
      & 0.864 & 10~min/$K{=}8$
      & 0.748 & 10~min/$K{=}8$ \\
    120~min
      & 0.851 & 40~min/$K{=}3$
      & 0.786 & 40~min/$K{=}3$
      & 0.727 & 40~min/$K{=}3$
      & 0.874 & 120~min/$K{=}1$
      & 0.753 & 10~min/$K{=}12$ \\
    240~min
      & 0.898 & 240~min/$K{=}1$
      & 0.822 & 80~min/$K{=}3$
      & 0.768 & 120~min/$K{=}2$
      & 0.893 & 120~min/$K{=}2$
      & 0.758 & 240~min/$K{=}1$ \\
    480~min
      & 0.910 & 240~min/$K{=}2$
      & 0.854 & 120~min/$K{=}4$
      & 0.828 & 240~min/$K{=}2$
      & 0.905 & 240~min/$K{=}2$
      & 0.775 & 240~min/$K{=}2$ \\
    \bottomrule
  \end{tabular}%
  }
\end{table*}

\subsubsection{Pareto frontier and minimum deployment cost}

\begin{figure}[!t]
  \centering
  \includegraphics[width=0.9\columnwidth]{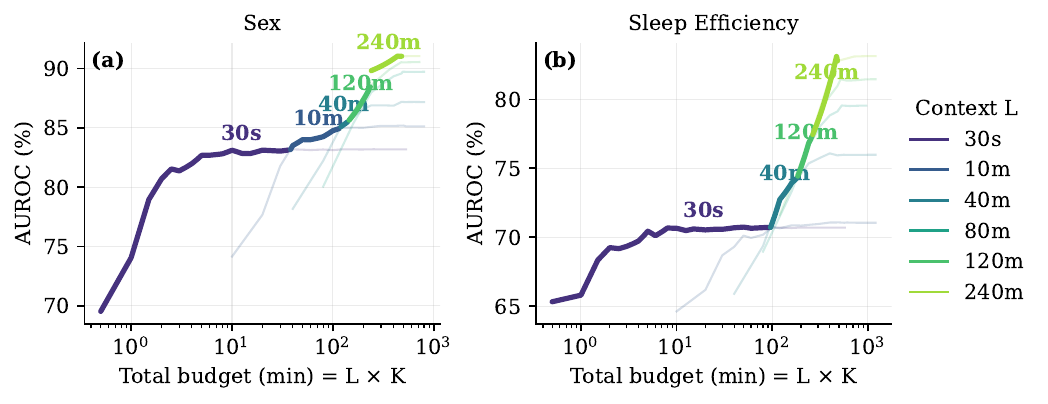}
  \caption{Iso-budget analysis for two representative tasks (Transformer,
  reduced-channel). Each panel overlays faded lines (all $(L,K)$ configurations,
  AUROC vs total budget $L \times K$) with a solid Pareto-optimal frontier 
  annotated with the optimal $L$ at each budget.
  \textbf{(a)} Sex: the frontier follows short-context aggregation at small
  budgets, then shifts onto the 240-min context once budget exceeds
  about 240~min.
  \textbf{(b)} Sleep efficiency: short-context aggregation plateaus near a
  ceiling ($\approx$71\% AUROC), which only shifting to progressively
  longer context can break past.
  Supplementary~Figure~S-11 shows the additional tasks.}
  \label{fig:iso_main}
\end{figure}

Figure~\ref{fig:iso_main} illustrates AUROC against total budget for two
representative tasks. Each faded line is one training context traced across
aggregation counts. The solid frontier connects the best AUROC
reachable at each budget, labeled with the context that achieves it. For
sex (panel~a), the best strategy changed
with budget: the 30-s context with many windows won at small budgets, but
the 240-min context overtook it beyond about 240~min; so aggregation
substituted for context only up to that threshold. Sleep efficiency
(panel~b) also favoured short-context aggregation at the smallest budgets,
but it plateaued at a much lower ceiling ($\approx$71\% AUROC) that no
further aggregation could break past; only longer training context did,
and once it took over, it held the frontier at every larger budget. So
context length was irreplaceable for this task.
Supplementary~Figure~S-11 extends this
to the remaining tasks: age showed the same budget-dependent change as sex,
apnea was best at a moderate 80-min context across most budgets, BMI stayed
flat, and the two secondary tasks gave noisy frontiers.
Supplementary~Figure~S-12 reframes this as a cost question: the minimum
signal budget needed at inference to reach each AUROC target. 
A deployment decision grid is shown in Supplementary~Figure~S-13, which
makes it easier to visualize, for a given recording budget, the best
achievable AUROC and the $(L, K)$ configuration that reaches it.

Figure~\ref{fig:waterfall} breaks the total AUROC gain over a minimal
baseline (MeanPool, 30~s, $K{=}1$) into three additive steps:
inference-time aggregation, longer training context, and better head architecture.
The two representative tasks shown are opposites. 
For BMI, the performance gain came
mostly from inference-time aggregation, with context adding the least. 
This matched the iso-budget flatness we saw before. 
For sleep efficiency, context length and head architecture
contributed about equally, together accounting for roughly 80\% of the total gain, confirming both
training context and temporal modeling as the primary drivers for this task.
Supplementary~Figure~S-14 gives the same decomposition for sex, age, apnea,
depression, and OSA.

\begin{table*}[!t]
  \caption{Modality ablation: AUROC under five training-time ablation
  conditions for five main tasks (LSTM, reduced-channel, $K{=}K_{\max}$). 
  \textit{All-mod}: all four groups active;
  $\Delta$: condition\,$-$\,All-mod.
  Context: 120~min for sex, apnea, sleep efficiency, and age; 40min for BMI (above its 10-min LSTM saturation $L^*$, to ensure $K_{\max} \geq 1$).}
  \label{tab:modality}
  \centering
  \resizebox{\linewidth}{!}{%
  \setlength{\tabcolsep}{3pt}
  \begin{tabular}{lcccccc}
    \toprule
    Task & All-mod & No BAS ($\Delta$) & No RESP ($\Delta$) & No EKG ($\Delta$)
         & Cardio ($\Delta$) & BAS only ($\Delta$) \\
    \midrule
    Sex classification
      & 0.872 & 0.803 ($-$0.069) & 0.861 ($-$0.011) & 0.799 ($-$0.074)
      & 0.800 ($-$0.072) & 0.781 ($-$0.092) \\
    Apnea detection
      & 0.832 & 0.792 ($-$0.040) & 0.775 ($-$0.057) & 0.794 ($-$0.038)
      & 0.766 ($-$0.066) & 0.729 ($-$0.103) \\
    Sleep efficiency
      & 0.778 & 0.695 ($-$0.083) & 0.776 ($-$0.003) & 0.765 ($-$0.013)
      & 0.667 ($-$0.111) & 0.773 ($-$0.005) \\
    Age-group prediction
      & 0.893 & 0.847 ($-$0.046) & 0.885 ($-$0.008) & 0.876 ($-$0.017)
      & 0.824 ($-$0.069) & 0.858 ($-$0.035) \\
    BMI (obese)
      & 0.756 & 0.721 ($-$0.035) & 0.766 ($+$0.010) & 0.751 ($-$0.005)
      & 0.675 ($-$0.081) & 0.742 ($-$0.014) \\
    \bottomrule
  \end{tabular}%
  }
  \vspace{2pt}
  \parbox{\linewidth}{\footnotesize
  BAS: brain activity signal group (EEG + electrooculography, EOG); RESP: respiratory channels;
  EKG: cardiac channels; EMG: electromyography.
  \textit{Cardio}: RESP+EKG active; BAS+EMG zeroed.
  \textit{BAS only}: BAS active; others zeroed.}
\end{table*}

\subsection{Long-context performance follows a predictable scaling law}

Sweeping to the longest contexts is expensive. The six context lengths
here span three orders of magnitude in training cost. Ideally, a task's
gain from long context could be predicted without running the expensive
training at all. For every task, AUROC rose with context length
along a smooth power-law curve that flattened toward a ceiling (Methods
equation~\eqref{eq:powerlaw}). Language-model scaling laws use the same
power-law form to predict a large model's performance from smaller, cheaper
runs. 

Here, the scaling axis is context length rather than model size. Because that
shape is regular, we fit the curve to the four cheapest contexts (30~s to
80~min) and used it to predict the two most expensive, holding 120 and
240~min out of the fit. The predictions matched the held-out values to
within 1.4 AUROC points on average (Supplementary~Figure~S-15;
Supplementary~Section~S-XVII.M).
Between the five main tasks, sleep efficiency was the one with slightly higher
error. This was expected: the AUROC for this task was still
rising with context at 240~min. Thus, the saturating fit underpredicted its actual AUROC, consistent with its context-irreplaceable behavior.
For the other tasks, though, the runs using cheap short-context
closely anticipated the expensive long-context ones. This is an early sign that
scaling-law extrapolation extends beyond language modeling.

\subsection{Longer context improves precision-recall}
\label{sec:results_pr}

To confirm that the AUROC gains reported above are not artifacts of a
single classification threshold, Figure~\ref{fig:prcurves} shows
precision-recall curves at four context lengths for two representative
binary tasks. Apnea (panel~a) shows the
largest improvement in average precision (AP) among the primary tasks,
rising from 0.755 at 30~s to 0.865 at 120~min, with gains spread across
the full recall range rather than concentrated at extreme operating
points. The curve is nearly saturated by 120~min. Sleep efficiency and sex
show a similar full-recall-range improvement pattern;
Supplementary~Figure~S-16 gives all four binary tasks at all six context
lengths. BMI (panel~b)
shows the opposite: near-flat AP across every context tested, with curves
that nearly overlap. This confirms its context-insensitivity holds in
precision-recall space as well as in AUROC.
Calibration, meaning how closely predicted probabilities match observed
outcomes, does not track these discrimination gains: it improves with
context for apnea but degrades for sleep efficiency and BMI
(Supplementary~Figure~S-17).

\begin{figure}[!t]
  \centering
  \includegraphics[width=0.75\columnwidth]{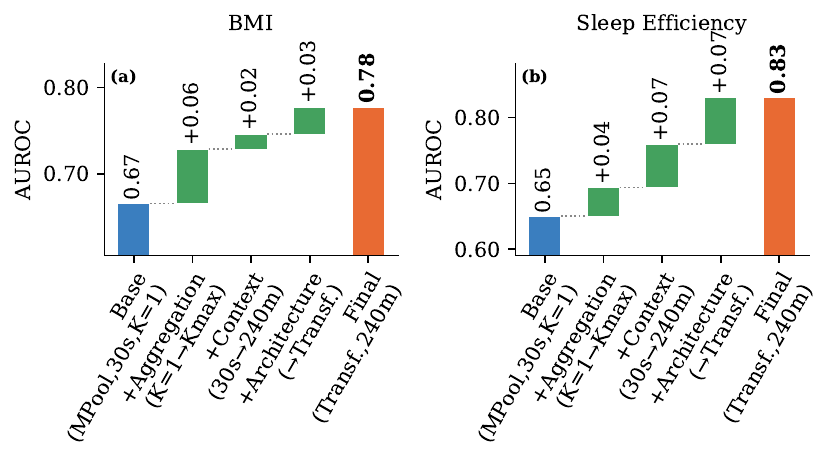}
  \caption{AUROC gain decomposition from a minimal baseline
  (MeanPool, 30~s, $K{=}1$) to the full system (Transformer, 240~min, $K{=}K_{\max}$).
  Each bar shows the additive contribution of one factor. Transf.: Transformer; MPool: MeanPool.
  \textbf{(a)} BMI: aggregation is the dominant factor; context adds least
  (context-insensitive).
  \textbf{(b)} Sleep efficiency: context and architecture contribute equally, together accounting for most of the gain; aggregation contributes least.
  Supplementary~Figure~S-14 shows decompositions for the additional tasks.}
  \label{fig:waterfall}
\end{figure}

\subsection{Longer context improves prediction consistency}
\label{sec:results_consistency}
Supplementary~Figure~S-18 is a heatmap for sex, BMI, sleep efficiency,
and apnea. The rows correspond to 300 randomly-drawn test subjects, grouped by their true
label (negative subjects together, positive subjects together, split by
a dashed line) and, within each group, ordered from most stable to most
variable prediction. Each column is a context length. Cell color shows
the model's predicted probability that the subject is positive: pale
means uncertain, close to a coin flip; deep red means confidently
positive; deep blue means confidently negative.

For sex, sleep efficiency, and apnea, cells start out pale and mixed at
30~s, then deepen and become uniform within each true-label group as
context grows: the positive group turns a consistent deep red, the
negative group a consistent deep blue. The model becomes both more
confident and more correct with longer context. A handful of rows in the
negative group stay red at every context length. These are subjects the
model confidently misclassifies as positive no matter how much context
it receives. Supplementary~Figure~S-19 quantifies this across the full
test set: 9 to 16\% of subjects in each binary task are never correctly
classified at any context length. BMI shows little change. Its cells stay
less confident at every context length, matching its low context
sensitivity.

Extended Data Figure~\ref{fig:extvariance} looks at this more closely,
for sex and sleep efficiency. For every subject, it takes that subject's
predicted probability in each inference window and computes how much it
varies across windows: a low value means the model gives nearly the same
answer every window, and a high value means the answer swings around.
Subjects are then split into two groups, correctly and incorrectly
classified at 240~min. Each group's spread of variance values is
drawn as a violin. A wide violin means that group covers a broad range of
variance; a narrow violin concentrated near the bottom means most
subjects in that group are highly consistent.
For sex, the two violins overlap at 30~s. By 240~min, the correct-subject
violin has collapsed to near zero, while the incorrect-subject violin
stays wide. Longer context therefore makes the model highly and
consistently confident specifically for the subjects it gets right.
Sleep efficiency does not follow. Its correct-subject violin is no narrower
at 240~min than at 30~s, and its spread is in fact wider, so for this task
longer context improves discrimination without making individual predictions
more self-consistent.
Supplementary~Figure~S-20 shows the violin plot for the rest of the tasks.

\subsection{Context sensitivity does not follow task difficulty}
\label{sec:results_sensitivity}

How much a task gains from longer context was not simply a function of how difficult the task is at short context. Supplementary~Figure~S-21 shows each task's
context sensitivity, the AUROC it gains from 30~s to its best context,
against its baseline AUROC at 30~s. Age and sex were the easiest tasks at
30~s but gained only moderately, while sleep efficiency and apnea were among the
hardest and gained the most. BMI was about as hard as apnea yet gained almost
nothing, showing that difficulty alone does not predict context-need. BMI was about as hard as apnea yet gained almost nothing, showing that difficulty alone does not predict context-need. Sleep efficiency and apnea are whole-night summary labels by construction (total sleep time over time in bed, TST/TIB, and AHI events per hour), so their low 30-s baseline and their large context gain are largely the same fact: a short window cannot estimate a whole-night quantity. BMI's flat gain, in contrast, reflects a task whose signal does not depend on integrating information across the night. The same pattern was observed for both LSTM and Transformer.

\subsection{Task-averaged performance rises with context}
\label{sec:results_aggregate}

Supplementary~Figure~S-22 summarizes context sweeping with one curve per head,
each averaged over the seven tasks. Panel~a plots the mean gain in AUROC over
the 30~s baseline against context length, with a $\pm$1 SD band. 
All three heads have a positive slope. Thus on average across tasks longer
context improves AUROC, showing that temporal context carries real predictive signal.
The Transformer scales fastest, about $+0.79$ AUROC points per doubling,
roughly twice the LSTM's $+0.35$ or MeanPool's $+0.41$. The LSTM and MeanPool slopes are nearly identical here, within one SD. On this averaged metric, sequence modeling and plain averaging
look alike while they are not task by task. As observed in previous sections, 
the LSTM beats MeanPool at long context in every main task. The
wide SD shadow around the curves is itself the point: tasks scale so 
differently that any single averaged curve hides the task-specific saturation 
the rest of the paper relies on.

\subsection{Full-channel configuration helps cardiorespiratory task}
\label{sec:results_channels}

Supplementary~Figure~S-23 overlays the saturation curves for the five main tasks across 
two channel sets using the Transformer head: the reduced 7--8 channels 
(the default configuration for all analyses in this paper) and the full 
${\leq}23$ channels, which takes full advantage of SleepFM's channel 
capability (Methods, \nameref{sec:channel_comparison}). For apnea, BMI, 
and sex, the full set consistently improves AUROC across the sweep, with 
gains of approximately $0.03$--$0.05$ for apnea and BMI and a smaller gain 
for sex. In contrast, sleep efficiency and age show little change. The two exploratory
tasks are not plotted: depression fluctuates in both directions, consistent
with sampling variability at $N < 250$, whereas OSA severity is consistently
worse under the full channel set at every context, a consistent sign we note
but do not build on given its small test set.

The full channel set roughly triples the number of channels and, consequently, 
the compute and memory required to encode each recording. This cost is justified 
primarily for the cardiorespiratory tasks: the reduced set already captures 
respiration and cardiac activity through a single airflow channel and a single 
cardiac channel, whereas the added effort belts, oximetry, and cardiac lead 
provide information that improves apnea, BMI, and sex prediction. Sleep efficiency 
and age gain little because the brain-activity channels relevant to these tasks 
are already included in the reduced set. Thus, the benefit of additional channels 
is task-dependent and arises when the reduced set omits channels containing 
information relevant to the prediction task.

\begin{figure}[!t]
  \centering
  \includegraphics[width=0.8\columnwidth]{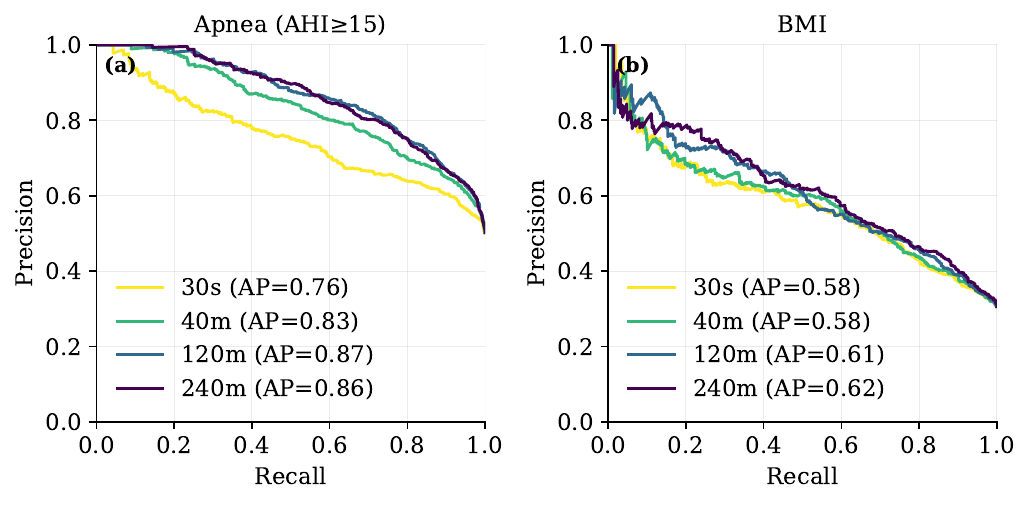}
  \caption{Precision-recall curves at four context lengths (30~s, 40~min,
  120~min, 240~min; Transformer, $K{=}K_{\max}$) for two representative tasks. AP: average precision.
  \textbf{(a)} Apnea: AP rises from 0.755 (30~s) to 0.865 (120~min),
  with gains across the full recall range,
  \textbf{(b)} BMI: near-flat AP (0.576--0.615), curves nearly overlap,
  confirming context-insensitivity.
  Supplementary~Figure~S-16 shows all four binary tasks at all six
  context lengths.}
  \label{fig:prcurves}
\end{figure}

\subsection{Modality group ablation}
\label{sec:results_ablation}

The modality-group ablation used the LSTM head with reduced-channel input 
at $L = 120$~min for sex, apnea, sleep efficiency, and age, and at $L = 40$~min for BMI, above its 10-min LSTM saturation context, to ensure at least one non-overlapping inference window ($K_{\max} \geq 1$). For each task, the \textit{All-mod} condition (all four 
signal groups active) served as the reference. 25 experiments were performed 
in total: five main tasks $\times$ five ablation conditions (modality groups 
and conditions defined in Methods, \nameref{sec:modality_ablation}). 
Table~\ref{tab:modality} reports the complete results, with Supplementary 
Figures~S-24 and~S-25 providing bar-chart and radar-chart visualizations,
 respectively.

The ablation reveals task-dependent differences in each modality's value. 
Apnea was most sensitive to the respiratory channel removal, which resulted in 
the largest single-group drop ($\Delta = {-}0.057$). Performance deteriorated 
further when only brain-activity channels were retained, producing the weakest 
condition overall ($\Delta = {-}0.103$). This pattern is consistent with the 
physiological basis of the task: apnea is identified through the occurrence 
and frequency of respiratory events, making respiratory signals more directly 
relevant than brain waves.

For sleep efficiency, brain-activity channels were the most important modality 
group ($\Delta = {-}0.083$). On the contrary, retaining brain-activity channels 
alone nearly matched the full-modality baseline, consistent with sleep efficiency 
being closely tied to EEG-based sleep staging. Cardiorespiratory channels alone 
performed worst ($\Delta = {-}0.111$), further indicating that the predictive 
signal for this task is predominantly neural rather than cardiorespiratory.

Sex classification showed a different pattern, with cardiac channels contributing 
slightly more than brain-activity channels ($\Delta = {-}0.074$ versus $-0.069$). 
This was also evident when considering each modality in isolation: cardiorespiratory 
channels alone reached higher AUROC than brain-activity channels alone. This is 
consistent with prior work showing that deep neural networks can predict sex 
from ECG waveforms with high accuracy, leveraging sex-related differences 
in ventricular rate, PR and QRS durations, QTc, and ST-segment 
morphology~\cite{siegersma2022}. SleepFM's cardiac representations plausibly 
capture some of this same sex-specific electrophysiological signal.

Age-group prediction also relied primarily on EEG channels, with 
their removal producing the largest performance drop ($\Delta = {-}0.046$). 
Removing either respiratory or cardiac channels had little effect. However, 
brain-activity channels alone did not fully recover the performance of 
the complete model. This suggested that age-related information was captured 
predominantly, but not exclusively, by brain signals.

BMI followed the same brain-activity-dominant pattern as age. The
cardiorespiratory-only condition performed worst ($\Delta = {-}0.081$), inferring that cardiorespiratory information alone cannot replace brain activity.
The results also point to a small role for EMG. Removing only brain
activity leaves EMG active and reaches 0.721 AUROC, but the
cardiorespiratory-only condition also zeroes EMG and drops further to
0.675. This fits a broader pattern in chin-EMG-based sleep classification:
one study found accuracy fell from 74\% in normal-weight subjects to
65--70\% in overweight and obese subjects~\cite{rehman2025}, so
muscle-activity channels may carry some BMI-relevant signal.

Supplementary~Figure~S-18 shows per-subject prediction stability (consistency
of individual predicted probabilities across repeated inference windows) for
sex, BMI, sleep efficiency, and apnea across context lengths;
predictions converge to uniform confidence as $L$ grows for all four tasks.

Extended Data Figure~\ref{fig:extvariance} quantifies this stability
directly for the two tasks that most clearly illustrate the effect: each
panel shows the distribution of within-subject standard deviation of
per-window predicted probabilities (at $K_{\max}$), stratified by whether
the subject was correctly (blue) or incorrectly (orange) classified at
240~min.
For sex (panel~a), the two distributions are nearly
indistinguishable at 30~s but diverge sharply with context length: by
240~min, correctly classified subjects show near-zero variance (the model
gives essentially the same prediction across every window), while
incorrectly classified subjects retain a broad, high-variance distribution.
Context length therefore sharpens model confidence specifically for the
subjects it gets right, not uniformly across all subjects.
Sleep efficiency (panel~b) shows a weaker version of the same pattern:
separation grows with $L$, but the correctly classified distribution
remains moderately wide even at 240~min rather than collapsing to
near-zero, consistent with this task's lower ceiling and residual
prediction difficulty at long context (Table~\ref{tab:saturation}).
Supplementary Figure~S-20 shows the remaining tasks (age, apnea, BMI,
depression, OSA). Age is a notable exception to the pattern above:
correctly classified subjects show \emph{higher} within-subject variance
than incorrectly classified ones at long $L$, the reverse of sex and sleep
efficiency.

\subsection{Relative context sensitivity, not saturation point, generalizes across encoders}
\label{sec:results_tsfm}

The results above show that context-length requirements are task-specific when
using SleepFM. To assess whether this pattern reflects
the tasks and underlying physiology rather than SleepFM's own pretraining, and
whether it generalizes across pretrained representations, we repeated the context-length
sweep for the five main tasks with three independently 
pretrained encoders: OSF~\cite{osf}, a sleep-PSG foundation model; PhysioOmni~\cite{physioomni}, a multimodal
physiological foundation model with no sleep-specific
pretraining; and Mantis~\cite{mantis}, a general-purpose time-series foundation model with
no physiological pretraining at all (Methods, \nameref{sec:tsfm_baselines}).

The broad ordering of tasks by context sensitivity was preserved across the additional 
encoders, although the relative magnitude of gains varied 
(Table~\ref{tab:crossmodel_transformer}). BMI showed 
the smallest gain for every encoder ($\Delta = {+}0.024$ to ${+}0.044$). Sleep efficiency 
and apnea detection, the latter evaluated only for encoders with a respiratory-signal pathway, 
consistently showed the largest gains, although their relative ordering varied: sleep 
efficiency showed a larger gain for SleepFM and OSF, whereas apnea showed a slightly larger 
gain for Mantis ($\Delta = {+}0.123$ vs.\ ${+}0.120$). Sleep efficiency continued to improve 
at the longest context evaluated for every encoder, consistent with the SleepFM results, 
while apnea reached saturation at $L^*{=}120$~min for SleepFM, OSF, and Mantis. Age showed 
an intermediate degree of context dependence ($\Delta = {+}0.034$ to ${+}0.062$). Sex 
classification exhibited the greatest variation across encoders: its gain was comparable 
to that of age for OSF and Mantis, but exceeded the gain for sleep efficiency with 
PhysioOmni ($\Delta = {+}0.130$), the only encoder in which sex showed the largest context-dependent 
gain among the five main tasks. This difference was associated with substantially 
different short-context performance: OSF reached 0.929 AUROC at 30~s, whereas PhysioOmni 
started at 0.754, leaving different amounts of headroom for improvement with additional context. 
The corresponding LSTM results are provided in Supplementary Table~S-XVII.

These results indicate that the task-dependent structure of context sensitivity extends 
beyond SleepFM, although its finer characteristics vary across encoders. The relative context 
sensitivity of the tasks was broadly consistent, whereas the context length at which performance 
plateaued was not. For example, the apparent plateau for BMI occurred at different context lengths 
across encoders and sequence heads (Table~\ref{tab:crossmodel_transformer}; 
Supplementary Table~S-XVII), despite the small overall gain. Sleep efficiency was the 
notable exception, continuing to improve through the longest context evaluated for every encoder 
and both sequence heads. This consistency in the relative sensitivity of tasks, together 
with encoder-specific differences in the magnitude and temporal profile of the gains, suggests 
that context dependence is influenced by the information requirements of the downstream task, 
while the precise context--performance relationship also depends on the representation provided 
by the encoder.

\begin{table*}[!t]
 \caption{Cross-model comparison (Transformer head, $K{=}K_{\max}$). 
 SleepFM shown at both channel configurations; OSF ran only on full-channel, PhysioOmni and Mantis only on reduced-channel. 
 \textbf{Bold}: each row's own saturation context $L^*$. $\Delta$: AUROC at $L^*$ minus AUROC at 30~s (same convention as Table~\ref{tab:saturation}). 
 ---: task not run for that encoder. $\dagger$: small test sets ($N{<}250$).}
 \label{tab:crossmodel_transformer}
 \centering
 \resizebox{\linewidth}{!}{%
 \footnotesize
 \setlength{\tabcolsep}{4pt}
 \begin{tabular}{ll*{6}{c}r}
   \toprule
   Task & Model & 30~s & 10~min & 40~min & 80~min & 120~min & 240~min & $\Delta$ \\
   \midrule
   Sleep efficiency
     & SleepFM (reduced-ch.)  & 0.707 & 0.711 & 0.760 & 0.796 & 0.815 & \textbf{0.831} & $+0.124$ \\
     & SleepFM (full-ch.)  & 0.707 & 0.715 & 0.761 & 0.791 & 0.798 & \textbf{0.825} & $+0.118$ \\
     & OSF (full-ch.)  & 0.714 & 0.740 & 0.773 & 0.794 & 0.802 & \textbf{0.841} & $+0.128$ \\
     & PhysioOmni (reduced-ch.)  & 0.693 & 0.709 & 0.738 & 0.766 & 0.788 & \textbf{0.816} & $+0.123$ \\
     & Mantis (reduced-ch.)  & 0.707 & 0.720 & 0.764 & 0.787 & 0.807 & \textbf{0.827} & $+0.120$ \\
   \addlinespace
   Apnea detection
     & SleepFM (reduced-ch.)  & 0.753 & 0.793 & 0.825 & 0.847 & \textbf{0.857} & 0.854 & $+0.103$ \\
     & SleepFM (full-ch.)  & 0.800 & 0.826 & 0.870 & 0.895 & \textbf{0.900} & 0.901 & $+0.101$ \\
     & OSF (full-ch.)  & 0.813 & 0.853 & 0.870 & 0.905 & \textbf{0.910} & 0.911 & $+0.097$ \\
     & PhysioOmni (reduced-ch.)  & --- & --- & --- & --- & --- & --- & --- \\
     & Mantis (reduced-ch.)  & 0.733 & 0.792 & 0.832 & 0.851 & \textbf{0.857} & 0.842 & $+0.123$ \\
   \addlinespace
   Sex classification
     & SleepFM (reduced-ch.)  & 0.832 & 0.851 & 0.872 & 0.897 & 0.905 & \textbf{0.910} & $+0.079$ \\
     & SleepFM (full-ch.)  & 0.843 & 0.867 & 0.899 & \textbf{0.925} & 0.929 & 0.920 & $+0.082$ \\
     & OSF (full-ch.)  & 0.929 & 0.938 & 0.950 & \textbf{0.959} & 0.963 & 0.954 & $+0.030$ \\
     & PhysioOmni (reduced-ch.)  & 0.754 & 0.817 & 0.864 & 0.879 & \textbf{0.884} & 0.877 & $+0.130$ \\
     & Mantis (reduced-ch.)  & 0.863 & 0.891 & 0.916 & 0.927 & \textbf{0.935} & 0.923 & $+0.072$ \\
   \addlinespace
   Age-group prediction
     & SleepFM (reduced-ch.)  & 0.854 & 0.870 & 0.877 & 0.900 & \textbf{0.902} & 0.905 & $+0.048$ \\
     & SleepFM (full-ch.)  & 0.859 & 0.869 & 0.887 & 0.905 & \textbf{0.908} & 0.911 & $+0.050$ \\
     & OSF (full-ch.)  & 0.907 & 0.922 & 0.931 & \textbf{0.941} & 0.942 & 0.942 & $+0.034$ \\
     & PhysioOmni (reduced-ch.)  & 0.807 & 0.832 & 0.845 & \textbf{0.852} & 0.852 & 0.854 & $+0.044$ \\
     & Mantis (reduced-ch.)  & 0.856 & 0.885 & 0.912 & \textbf{0.918} & 0.923 & 0.919 & $+0.062$ \\
   \addlinespace
   BMI (obese)
     & SleepFM (reduced-ch.)  & 0.747 & 0.755 & 0.755 & 0.769 & 0.766 & \textbf{0.777} & $+0.030$ \\
     & SleepFM (full-ch.)  & 0.777 & 0.788 & 0.801 & \textbf{0.811} & 0.812 & 0.816 & $+0.034$ \\
     & OSF (full-ch.)  & 0.823 & 0.841 & 0.842 & \textbf{0.847} & 0.848 & 0.845 & $+0.024$ \\
     & PhysioOmni (reduced-ch.)  & 0.702 & 0.728 & 0.735 & 0.735 & 0.737 & \textbf{0.746} & $+0.044$ \\
     & Mantis (reduced-ch.)  & 0.746 & 0.774 & \textbf{0.782} & 0.778 & 0.781 & 0.770 & $+0.036$ \\
   \addlinespace
   \midrule
   OSA severity$^\dagger$
     & SleepFM (reduced-ch.)  & 0.789 & 0.804 & 0.853 & \textbf{0.888} & 0.856 & 0.861 & $+0.098$ \\
     & SleepFM (full-ch.)  & 0.755 & 0.762 & 0.791 & \textbf{0.814} & 0.814 & 0.818 & $+0.058$ \\
     & OSF (full-ch.)  & 0.867 & 0.868 & 0.906 & 0.877 & \textbf{0.914} & 0.887 & $+0.048$ \\
     & PhysioOmni (reduced-ch.)  & --- & --- & --- & --- & --- & --- & --- \\
     & Mantis (reduced-ch.)  & 0.818 & 0.837 & 0.872 & 0.887 & 0.879 & \textbf{0.903} & $+0.085$ \\
   \addlinespace
   Depression screening$^\dagger$
     & SleepFM (reduced-ch.)  & \textbf{0.756} & 0.739 & 0.750 & 0.749 & 0.754 & 0.746 & $+0.000$ \\
     & SleepFM (full-ch.)  & 0.738 & 0.742 & \textbf{0.752} & 0.756 & 0.740 & 0.741 & $+0.014$ \\
     & OSF (full-ch.)  & 0.762 & 0.770 & \textbf{0.777} & 0.781 & 0.776 & 0.765 & $+0.015$ \\
     & PhysioOmni (reduced-ch.)  & 0.718 & \textbf{0.729} & 0.725 & 0.722 & 0.702 & 0.726 & $+0.011$ \\
     & Mantis (reduced-ch.)  & 0.751 & 0.748 & 0.755 & 0.746 & \textbf{0.760} & 0.755 & $+0.009$ \\
   \bottomrule
 \end{tabular}%
 }
\end{table*}

Absolute performance, in contrast, varied substantially across encoders and did not 
follow a uniform ordering. OSF achieved higher AUROC than SleepFM for sex, age, and BMI, 
including in cohorts confirmed to have no subject-level overlap with OSF's pretraining data 
(Supplementary Section~S-XVIII.A). For sleep efficiency and apnea, OSF also showed modestly 
higher pooled AUROC than SleepFM across the evaluated contexts, although this advantage 
was not consistent across individual cohorts (Supplementary Section~S-XVIII.A). PhysioOmni 
generally achieved lower performance than SleepFM on comparable tasks, with the largest 
differences observed for sex and BMI at short contexts; these gaps narrowed for sex and 
BMI but remained relatively stable for age and sleep efficiency. Mantis outperformed 
SleepFM on sex and age, and on the smaller-cohort OSA severity task at most evaluated 
contexts, while remaining closely matched on apnea and BMI and slightly lower on sleep 
efficiency at long contexts. These differences highlight that absolute performance is 
influenced by the encoder and its pretraining, architecture, and supported input channels. 
Accordingly, the consistency of context-dependent trajectories, rather than absolute 
performance levels, is the more relevant comparison for assessing whether task-specific 
context sensitivity generalizes across encoders.

Low-rank adaptation (LoRA) fine-tuning produced task-dependent changes relative to frozen probing 
(Supplementary Table~S-XXV). For OSF, for which the fine-tuning sweep had the
broadest coverage, fine-tuning improved apnea ($+0.2$ to $+2.3$ percentage points)
and age ($+0.2$ to $+1.5$ points) at every evaluated context. Sex showed a mixed,
context-dependent effect instead: fine-tuning improved performance at short context
(up to $+1.2$ points at 10~min) but reduced it at longer context (down to $-0.9$
points at 120~min). BMI showed a small, mostly negative effect ($-0.9$ to $+0.5$
points), and sleep efficiency was mostly negative and never showed a clear benefit
($-2.1$ to $+0.4$ points). The available PhysioOmni fine-tuning results improved over
the frozen encoder at three of the four matched configurations, the exception being
sleep efficiency at 30~s ($-0.3$ points), although coverage
was limited (Supplementary Table~S-XXV). For Mantis, which was fine-tuned with the LSTM
head only and is therefore compared against LSTM-head frozen results
(Supplementary Table~S-XXVI), fine-tuning did not improve over
frozen probing on any task: eight of the eleven completed
task~$\times$~context cells were negative and the three positive ones reached
at most $+0.7$ points.
Across all three encoders, then, parameter-efficient fine-tuning was not a reliable
improvement over frozen probing, at least for the tested short contexts, 
and the direction of its effect depended on both
encoder and task. Context-dependent trajectories were unaffected by the adaptation
protocol: for every encoder and task with fine-tuning results, AUROC still increased
with context over the evaluated range, matching the frozen-encoder behavior.

Complete per-encoder context-length sweeps and head comparisons for OSF, PhysioOmni,
and Mantis are given in Supplementary Tables~S-XVIII--S-XXIII, and fine-tuning coverage
for each encoder, with the reason each sweep stops where it does, in Supplementary
Table~S-XXIV. 
Supplementary Figures~S-26 and S-27
extend the $K$-aggregation and iso-budget-heatmap analyses of Figures~2 and~3 across all
four encoders. Given the incomplete and encoder-dependent coverage of the fine-tuning
experiments, these results are treated as complementary evidence rather than as a
systematic cross-encoder comparison.


\section{Discussion}
\label{sec:discussion}
Across the PSG-based AI literature, context length has largely been treated as an 
engineering convention rather than a scientific question. For subject-level prediction, 
models have taken one of two approaches: consuming the full night as a single 
representation~\cite{fox2025}, or partitioning it into fixed windows, each treated as 
an independent sample carrying the subject-level label. In the latter case, window 
duration is typically inherited from the standard 30-s scoring epoch or chosen 
from a limited set of candidates without systematic justification
~\cite{sleeptransformer,iitnet}. For sequential tasks such as sleep staging or event 
detection, the same choice reappears as neighbourhood size around each prediction point, 
again drawn from widely-used defaults or tuned on a validation fold rather than studied 
directly. Where context size has been varied systematically, such comparisons have 
largely stayed within sleep staging~\cite{seqsleepnet,sleeptransformer,lseqsleepnet}, 
leaving patient-level clinical prediction without a corresponding investigation. 
This leaves a basic question unanswered: on what basis should context length be chosen, 
and does more context always help?

Within the cohorts and encoder studied here, the answer was strongly task-dependent
and not predictable a priori. As expected given its derivation from EEG-scored staging 
distributed over all sleep cycles, sleep efficiency prediction benefited from longer 
context throughout the sweep, continuing to rise at every context length evaluated up 
to the longest tested, 240~min. Apnea showed a
similar pattern, with both heads saturating only at $L^* = 120$~min. Respiratory
event frequency varies with body position, sleep stage, and progressive
desaturation, so the cumulative burden of breathing dysregulation only becomes
apparent over a substantial span of the recording. Sex continued improving through the maximum
evaluated context of 240~min for the Transformer (LSTM: 120~min), suggesting
the sex-discriminative cardiac and neural signatures continue to accumulate
beyond two hours; the LSTM reaches earlier saturation with a smaller total
gain (Supplementary~Tables~S-XII and~S-XIII). Age plateaued at
$L^* = 120$~min (Transformer) and 80~min (LSTM), with age-related changes in
EEG architecture and autonomic tone adequately sampled within two hours,
consistent with deep-learning evidence that biological age is robustly
decodable from PSG and carries prognostic value beyond chronological
age~\cite{brinkkjaer2022}. BMI
classification showed minimal context benefit for both heads (Transformer
$\Delta = {+}0.030$ across the full sweep; LSTM $L^* = 10$~min,
$\Delta = {+}0.002$), consistent with the hypothesis that the relevant
predictive signal (likely cardiorespiratory microstructure associated with
subclinical sleep-disordered breathing) is captured by brief segments and does
not accumulate meaningfully with longer exposures in these data.

Not every task was reliably predictable from the SleepFM representations. 
The six additional targets screened (Results, \nameref{sec:overview}; Supplementary~Section~S-VII.B) 
showed limited predictive performance and no meaningful context-length sensitivity, and were 
therefore not carried forward into the primary analysis. For these targets,
the predictive information may be absent from overnight PSG signals,
inaccessible to the SleepFM representation, or obscured by label noise.
Whether these null results reflect inherent limits of PSG-based prediction or
constraints of the present cohort and label quality remains an open question
that future studies with richer phenotyping may be better positioned to answer.

A related question is whether inference-time aggregation of short windows can substitute for long-context training at a fixed signal budget. In resource terms, this is a question of whether allocating 
less compute to training, and more to inference-time aggregation achieves equivalent performance. Along these iso-budget contours, aggregating predictions from multiple short-context
windows can partially recover the performance of a single long-context forward pass
at matched budgets, consistent with the variance-reduction effect of averaging
partially independent predictions over the recording. However, this advantage is
bounded: even exhaustive aggregation over the full night from a model trained at
30~s did not reach the performance of a model trained at 80~min 
, confirming that inference-time averaging cannot fully substitute
for the integrative capacity that emerges from training on extended sequences. The gain decomposition (Figure~\ref{fig:waterfall}) makes these relative contributions
quantitative: for sleep efficiency, context ($\Delta_L$) and architecture ($\Delta_{\mathrm{arch}}$) gains are roughly equal and together account for
approximately 80\% of the total AUROC improvement from the minimal baseline, while
for BMI the aggregation gain ($\Delta_K$) dominates and context
contributes least, providing a compact per-task signature of which factor to
prioritize. For tasks with short observed saturation contexts, a lightweight
model trained on brief windows with cheap test-time aggregation may closely
approximate the performance ceiling at substantially lower GPU memory cost. For
context-sensitive tasks, investment in long-context training was not recoverable
through aggregation alone in our experiments. Whether a given task warrants
long-context training will depend on the task's saturation behavior, which may
differ from what we observed as cohort composition and label quality change, and on
the minimum performance threshold acceptable for a given clinical use case.
The present results also suggest that, for these tasks and this encoder,
approximately five inference windows captured most of the aggregation benefit,
with further scaling of $K$ yielding diminishing returns; whether this holds more
broadly across tasks and encoders remains to be seen.

These trade-offs translate directly into deployment guidance. Reaching
AUROC~$\geq 0.85$ required training at $L \geq 120$~min for every task that could
reach it at all (sex, age, apnea, sleep efficiency); no amount of
inference-time aggregation from 30-s windows closed this gap, and BMI could not
reach this target at any budget, consistent with its low overall ceiling
(Supplementary~Figure~S-12). Conversely, sex and age met the
same threshold from a 30-min total recording budget when paired with many
short-context inference windows rather than a single long one
(Supplementary~Figure~S-13), a materially cheaper deployment configuration than
defaulting to full-night context. The optimal allocation therefore shifts
systematically with the available budget: many cheap windows at small budgets, a
single long-context pass once the budget is large enough to afford it, exactly the
crossover behavior captured by the iso-budget contours above
(Figure~\ref{fig:heatmap}). This cost-performance frontier is itself cheap to
estimate: fitting it from only the four least expensive context budgets predicted
performance at the two most expensive to within ${\sim}1.4$ AUROC points on average
(Results), so characterizing a new task's temporal-context requirements need not
require running the full, most expensive sweep. This mirrors a use of scaling
laws that has become routine in large language model development, where cheap
runs are fit and extrapolated to forecast expensive ones before they are
trained~\cite{chinchilla,montgomery2025}; the present result is, to our knowledge,
an early demonstration that the same style of reasoning is useful for a
context-length choice in a clinical, physiological-signal setting.

The choice of sequence-modeling architecture is a separate dimension along which
the literature has varied considerably (Supplementary~Table~S-X summarizes the
segment length and aggregation mechanism of each model discussed below). Recurrent networks, particularly bidirectional
LSTMs, were the dominant architecture for multi-epoch PSG analysis for
much of the past decade, used in staging models such as IITNet~\cite{iitnet} and in
clinical prediction pipelines. The SeqSleepNet-to-SleepTransformer
progression~\cite{seqsleepnet,sleeptransformer}, a within-group
swap of recurrent for attention-based sequence aggregation on the same staging task
(though the tuned sequence length also shifted, from 20--30 to 21 epochs), and
independent evidence from AttnSleep~\cite{attnsleep}, where attention over
sub-epoch features outperforms a comparable recurrent design for single-channel EEG
staging, indicate that the attention advantage generalizes beyond one architecture family.
The same advantage extends outside sleep staging entirely: the EEG
Conformer~\cite{eegconformer} shows a closely related convolutional-attention
design outperforming recurrent and convolutional baselines on single-channel EEG
decoding for motor-imagery and emotion-recognition tasks, unrelated to sleep.
Transformer-based architectures, with self-attention enabling direct
modeling of dependencies at arbitrary temporal distances, have since become
standard in PSG models. More recently, state-space models
of the Mamba family, adopted in SleepMaMi~\cite{sleepmami} as the macro-encoder
for full-night temporal structure, offer sub-quadratic sequence scaling as an
alternative to attention-based designs. At the other end of the complexity spectrum,
mean-pooling across the context window provides no mechanism for exploiting temporal
ordering and thus constitutes a critical lower bound against which the benefit of
sequence modeling must be measured. In the present work, the
Transformer head's advantage over the LSTM was itself context-dependent
rather than a fixed offset: at short contexts ($L \leq 40$~min) the LSTM
matched or exceeded the Transformer for BMI, age, sleep efficiency, and
apnea, and only at longer contexts did the Transformer pull ahead, with the
margin then widening for context-sensitive tasks with long saturation
thresholds (sex, sleep efficiency, and apnea) and staying narrow for
early-saturating tasks (BMI and age). Sex was the one task
where the Transformer led at every context. The Transformer appears better suited to long contexts because self-attention can
directly connect any two patches regardless of distance, whereas the LSTM must
propagate information step by step and may lose long-range dependencies as the
sequence grows. Against this non-temporal lower bound, H3 is confirmed: MeanPool falls below both
temporal heads at every task and context length, but the gap is task-specific.
The Transformer-over-MeanPool advantage grows monotonically with $L$ for
temporally structured tasks: from $+0.052$ at 30~s to $+0.092$ at 240~min for sex;
$+0.028$ to $+0.093$ at $L^*$ for apnea; and $+0.013$ to $+0.071$ at $L^*$ for
sleep efficiency. It remains near zero for BMI ($+0.018$ to $+0.031$;
Table~\ref{tab:heads}). MeanPool comes within 0--3~AUROC points of the temporal
heads for BMI and 4--6~points for age at long $L$, confirming that for these
tasks the predictive
signal resides largely in per-patch marginal statistics rather than temporal ordering.
This mirrors findings that simple non-temporal baselines can match attention-based
models when the target does not reward sequence structure~\cite{zeng2023}, and
positions mean-pooling as a meaningful lower bound rather than a trivially weak
competitor.

The modality ablation results provide a partial physiological grounding for the
saturation patterns observed across tasks. Sleep efficiency prediction is almost
entirely driven by the brain activity modality group: removing EEG and EOG from the
embedding reduces AUROC by 0.083, while using only these channels essentially matches
the full-modality baseline, confirming that sleep efficiency's grounding in EEG-based
staging is preserved in the SleepFM representation. Apnea is most sensitive to respiratory channel removal ($\Delta = -0.057$),
as expected from the mechanistic definition of AHI in respiratory event counts.
EEG channels also contribute meaningfully, likely via cortical arousal signatures
that terminate apneic events; this mirrors the ablation design of OSF~\cite{osf},
who zeroed respiratory channels to assess model dependence on hypopnea and
desaturation events. The most unexpected finding concerns sex:
cardiac channel removal produced the largest single-group leave-one-out drop
($\Delta = -0.074$) versus neural removal ($\Delta = -0.069$); the more robust
evidence is the keep-only contrast, where retaining only cardiorespiratory channels
(0.800) outperforms retaining only brain-activity channels (0.781). This finding
is consistent with deep-learning evidence that sex is robustly decodable from the
ECG alone at approximately 90\% accuracy~\cite{attia2019}, and with the broader
observation that cardiac rhythm encodes substantially more physiological state than
its classical diagnostic role implies~\cite{sridhar2020}; the result thus reframes
an apparent anomaly as an expected consequence of cardiac information content rather
than an artifact of the frozen-embedding approach. Whether sex-based cardiac
signatures are a primary target for the SleepFM encoder or a correlate of
physiological factors that co-vary with sex in the training cohort remains open.
BMI presents the least interpretable modality profile: no single leave-one-out
group is individually necessary (all $|\Delta| \leq 0.035$), yet keeping only
cardiorespiratory channels (zeroing BAS and EMG) drops performance by
$\Delta = -0.081$, more than any single removal; the ablation is evaluated
at 40~min context (above BMI's 10-min saturation $L^*$) to ensure $K_{\max} \geq 1$.
This pattern suggests a non-additive interaction, possibly through cardiorespiratory
coupling patterns altered by adiposity-related sleep-disordered breathing, that
neither modality encodes alone. More broadly, every modality ablation degrades
performance smoothly without a catastrophic single-group failure, consistent with
the missing-modality robustness documented for multimodal sleep
models~\cite{coresleep} and the channel-placement robustness built into fully
convolutional staging architectures~\cite{usleep}, and with the leave-one-out contrastive pretraining
of the SleepFM encoder~\cite{sleepfm}. These observations invite a conjecture: tasks whose predictive signal
resides in EEG-grounded features detectable at any point in the night tend to saturate
at shorter contexts, while tasks relying on cardiorespiratory dynamics that unfold over
multiple cycles require more of the recording. 
This pattern is consistent with reports that sex and age are decodable from brief EEG recorded during wakefulness using both classical and deep learning classifiers~\cite{khayretdinova2024,engemann2022}, suggesting these signals may reflect general properties of brain electrical activity rather than sleep-specific processes.
The channel-count comparison
(Supplementary~Figure~S-23) is consistent with this picture: adding the full
channel set benefits apnea, sex, and BMI (the tasks most dependent on
cardiorespiratory modalities) while sleep efficiency and age show little change,
suggesting the additional channels add signal primarily where the relevant
physiology is cardiorespiratory in nature. Whether the modality-saturation conjecture
holds systematically, and whether it is consistent with what sleep scientists and
electrophysiologists understand about the temporal organization of these signals,
merits dedicated investigation. 

The qualitative pattern of context-length saturation and relative task ranking
was consistent across three independent head architectures, two channel
configurations (fast and full), and two aggregation strategies (mean
probability and majority vote). A subset of configurations was repeated
independently; the resulting AUROC values were numerically close and showed
the same directional trends, supporting the conclusion that the reported
orderings are structural properties of the tasks rather than artifacts of
a particular training run.

The encoder was frozen throughout so that the observed context--performance curves 
primarily reflect temporal integration by the sequence heads, rather than changes in 
the encoder representation during fine-tuning. This follows the standard frozen-backbone 
probing paradigm and allows the contribution of the downstream temporal model to be 
examined in isolation. The trade-off is that the resulting context requirements remain 
conditional on the representation provided by the pretrained encoder. Because the 
primary experiments used SleepFM, the observed $L^*$ values should not be interpreted 
as representation-independent thresholds imposed by sleep physiology. A differently 
pretrained or fine-tuned encoder may distribute task-relevant information differently 
across temporal segments, shifting the context length at which performance plateaus 
even when the broader pattern of task-dependent context sensitivity remains unchanged.
We tested this by repeating the context-sweep training with three 
independently pretrained frozen encoders: OSF, PhysioOmni, and
Mantis (Results, \nameref{sec:results_tsfm}), spanning sleep-specific,
general-physiological, and non-physiological pretraining respectively. 
The broad relative context sensitivity of the tasks was preserved across 
encoders, whereas the magnitude and precise temporal profile of the gains varied. 
This consistency supports the interpretation that the relative need for temporal 
context is related to the information requirements of the downstream tasks rather 
than being specific to SleepFM's pretraining. 
Comparisons with other sleep foundation models, 
including SleepMaMi~\cite{sleepmami} and SleepFounder~\cite{sleepfounder}, 
would also be valuable.

Because 240~min was capped by the longest
context at which every cohort retained its full subject count after the consistency
filter (Methods, \nameref{sec:sweep}), sleep efficiency and sex,
both still rising at the longest tested context, may have a true $L^*$ beyond
240~min; extending the cohort filter or the compute budget to test longer contexts
is a natural direction for follow-up work. The cohorts used, while
collectively spanning a broad demographic range, differ in acquisition hardware,
scoring conventions, disease prevalence, and label provenance in ways that may
confound task-specific conclusions when subjects are pooled for training. Tasks
with small effective test sets (229 and 161 subjects for the depression and
OSA tasks, respectively) are susceptible to sampling variability,
and their non-monotonic saturation curves should not be over-interpreted. The gap
between the 30-s and 10-min context lengths is the largest uninformative
interval in the sweep, and intermediate values would resolve whether the steep
performance gain observed over this range represents a structural transition or a
smooth monotonic improvement.

Beyond these study-specific constraints, two structural gaps limit the scope of
the present observations. First, the combined cohort of approximately 16,000
subjects is modest relative to the scale at which recent foundation models have
been trained and evaluated: SleepFM~\cite{sleepfm_natmed}, for instance, operated
on approximately 65,000 participants and 585,000 hours of recordings. Whether the
saturation patterns observed here replicate or shift in meaning at that scale
remains an open empirical question. In particular, larger training cohorts tend to raise
short-context performance disproportionately, as more subjects allow the model to extract
richer information from brief per-patch statistics; if so, the absolute gain from
extending context would compress even if the qualitative saturation ordering were
preserved, and verifying whether context length remains a significant factor at that
scale is a natural direction for future work. Second, the task set is limited to
cross-sectional phenotypes derivable from questionnaires and study records.
Longitudinal disease risk outcomes, such as incident dementia, cardiovascular
events, or mortality, which SleepFM assessed across 130 conditions using
electronic health record (EHR)-linked survival models~\cite{sleepfm_natmed}, were not accessible here,
as such linkage requires large prospective cohorts and data-sharing arrangements
beyond our scope. Whether context-length saturation behaves differently for
these outcomes remains an open question for future work.

More broadly, the observations reported here depend on data scale, cohort
composition, signal and label quality, model learning capacity, and training
configuration; factors that vary substantially across published work but are
rarely reported with sufficient detail to permit principled comparison. This is
part of a systemic challenge: unlike language, image, or audio domains, where
large shared benchmarks and standardized protocols have enabled rapid cumulative
progress, physiological signal analysis with AI remains fragmented across
proprietary data, heterogeneous acquisition systems, and inconsistent conventions
in which context-length choices, aggregation strategies, and label-quality
assumptions are treated as implementation details rather than experimental
variables. Against this backdrop, the results reported here establish that context
length matters, that it matters differently across tasks, and that the trade-off
between long-context training and inference-time aggregation has measurable
performance consequences; questions the field has not previously examined in
a controlled, multi-task setting. What this and similar studies can contribute
is a transparent account of the conditions under which results were obtained, so
that subsequent work can reproduce findings in new settings, identify factors
responsible for divergence, and progressively build a coherent empirical baseline
for principled PSG model design.

\label{sec:conclusion}
This paper shows that the amount of overnight recording required for clinical prediction is neither fixed nor universal. Some tasks were well served by a few minutes of signal aggregated at inference, whereas others required substantially longer training context that no amount of aggregation could recover. Sweeping six context lengths across seven clinical tasks and four cohorts with a frozen foundation-model encoder made these task-specific requirements concrete and measurable, while demonstrating that longer context is not universally justified given its greater training and deployment cost. Inference-time aggregation partially recovered performance at matched signal budgets but could not substitute for long-context training on context-sensitive tasks, with a small number of inference windows capturing most of the available benefit. Temporal heads also gained increasing advantage over mean pooling as context grew, with the Transformer generally outperforming the LSTM, and both gaps were widest on the most context-sensitive tasks. Together, these findings establish temporal context as a consequential, task-specific design variable in PSG model development, with direct implications for compute efficiency. Because the most informative context lengths are also the most expensive to evaluate, scaling-law-style extrapolation borrowed from language-model research provided a practical way to predict performance at expensive settings from cheaper, shorter ones and estimate whether longer context is worth its cost before training it. The saturation profiles, iso-budget characterization, and cost-forecasting frontier reported here are specific to this encoder, these cohorts, and this training protocol, which are described in full to enable reproduction and extension. They provide a concrete empirical baseline for future sleep studies investigating larger cohorts, richer clinical targets, and alternative encoder architectures.


\section{Methods}
\label{sec:methods}

We trained and evaluated lightweight sequence-classification heads on top of 
SleepFM embeddings~\cite{sleepfm} extracted from overnight PSG recordings.
For each combination of clinical task, head architecture, and context length~$L$,
an independent model was trained and evaluated.
The encoder was kept entirely frozen throughout; the only variable across models
was the temporal context window presented to the sequence model.

\subsection{PSG datasets}
\label{sec:datasets}

We used four overnight PSG cohorts from the National Sleep Research Resource
(NSRR)~\cite{nsrr}: the Sleep Heart Health Study (SHHS)~\cite{shhs, shhs_data}, the
Osteoporotic Fractures in Men Sleep Study (MrOS)~\cite{mros}, the Apnea
Positive Pressure Long-term Efficacy Study (APPLES)~\cite{apples}, and the
Stanford Technology Analytics and Genomics in Sleep study
(STAGES)~\cite{stages, stages_data}. 

Subjects were excluded if they lacked a valid PSG recording or annotation file, had corrupted signals, 
or had recordings shorter than 240~min, corresponding to the longest context window evaluated. 
This cohort-consistency criterion ensured that the same set of subjects was 
retained across all context lengths. 
After applying the filters, the final cohort consisted of approximately 16{,}350
overnight recordings (SHHS: 8{,}443; MrOS: 5{,}471; APPLES: 1{,}084;
STAGES: ${\approx}$1{,}350), counting each study visit as a separate recording.
For each task, only subjects with available labels for the corresponding prediction
target were included in the analysis.
Full cohort descriptions, recording montages, and per-task subject counts
are provided in Supplementary Section~S-I.


\subsection{Signal preprocessing}
\label{sec:preprocessing}

To ensure consistent inputs across heterogeneous PSG datasets,
all recordings underwent a standardized preprocessing pipeline consisting of
channel harmonization, noise removal, resampling, signal normalization, and splitting.
Figure~\ref{fig:preprocessing}(a) illustrates these stages.
The individual preprocessing steps are described below.

\subsubsection{Channel mapping and modality grouping}

Raw PSG recordings exhibit substantial variability in channel design across
recording systems and clinical sites. Channel names were standardized to a common 
canonical set to resolve naming differences across recording systems and montages.
Channels were then assigned to four modality groups aligned with the SleepFM
architecture~\cite{sleepfm}: \textbf{BAS} (EEG and EOG), \textbf{RESP}
(respiratory), \textbf{EKG} (cardiac; electrocardiography, ECG), and \textbf{EMG}
(chin and leg electromyography).

Within each modality group, channels were selected according to a fixed priority
order to maximize consistency across cohorts:
\begin{itemize}
  \item \textbf{BAS}: C3-M2, C4-M1, LOC, ROC, O1-M2, O2-M1, F3-M2, F4-M1.
  \item \textbf{RESP}: airflow, thoracic effort, abdominal effort, SpO$_2$,
        heart rate, snore, respiratory rate.
  \item \textbf{EKG}: primary, secondary, and tertiary leads.
  \item \textbf{EMG}: chin, left leg, right leg.
\end{itemize}

Channels absent from a given recording were represented as zero-padded slots
accompanied by a boolean mask; the attention-pooling layer within each SleepFM
modality encoder ignores masked positions, so absent channels contribute nothing
to the modality embedding. For the experiments reported here, up to 4 BAS,
1 RESP, 1 EKG, and 2 EMG channels were used per recording, retaining the
derivations most consistently available across all four cohorts.

\subsubsection{Filtering, resampling, and normalization}

Each available channel was processed through three sequential steps. First, a
zero-phase finite impulse response (FIR) bandpass filter was applied; FIR filters were chosen for their
linear phase response, which preserves the temporal waveform structure required
by the SleepFM convolutional tokenizer. Passband cutoffs were set to
retain clinically relevant frequency content for each modality: 0.3--35\,Hz for
EEG and EOG; 0.5--45\,Hz for EKG; 10--100\,Hz for EMG; and 0.05--2\,Hz for
respiratory channels. Second, all channels were resampled to 128\,Hz using
polyphase decimation/interpolation, the sampling rate required by the SleepFM
tokenizer~\cite{sleepfm}. Third, each channel was independently z-scored over
the full recording: the recording-level mean and standard deviation were used to
standardize the signal to zero mean and unit variance. 
Flat channels were mean-centered and left at unit scale; residual missing or extreme
values after normalization were clipped to zero or $\pm 10$.

\subsubsection{Data splitting}

Subjects were partitioned into training (70\%), validation (15\%), and
test (15\%) using stratified random assignment at the \emph{subject} level, 
independently for each task using the set of subjects with a valid label for 
that task. The partition was held fixed across context lengths

\subsection{Clinical prediction tasks}
\label{sec:tasks}

All tasks are binary or multi-class classification from night-level labels derived
from validated clinical instruments [Epworth Sleepiness Scale (ESS), Beck Depression
Inventory version~II (BDI-II), and Patient Health Questionnaire-9 (PHQ-9)]
or from PSG-derived
indices pre-scored by the dataset curators using standard sleep scoring software and 
provided in NSRR data releases. No labels were computed by our pipeline from the raw 
signals used as model inputs. All tasks were evaluated with all
three head architectures across all six context lengths.
Task definitions are listed in Table~\ref{tab:tasks}.

\begin{table*}[!t]
  \caption{Clinical prediction tasks used in this study. $N$ is the approximate
  number of subjects (post cohort filter). AHI: apnea--hypopnea index (events/h);
  BDI-II: Beck Depression Inventory-II; PHQ-9: Patient Health Questionnaire-9;
  TST/TIB: total sleep time / time in bed; REM: rapid eye movement sleep. Balanced accuracy at a
  validation-optimized threshold ($t^*$) is reported additionally for binary tasks
  with minority prevalence below 40\% (see \nameref{sec:evaluation}).
  Depression screening and OSA severity have far smaller $N$ than the other
  five tasks and are treated as secondary, exploratory results throughout.}
  \label{tab:tasks}
  \centering
  \resizebox{\linewidth}{!}{%
  \setlength{\tabcolsep}{3pt}
  \begin{tabular}{>{\small\raggedright\arraybackslash}p{70pt} p{36pt} p{85pt} p{65pt} p{175pt}}
    \toprule
    Task & $N$ & Datasets & Label source & Threshold / definition \\
    \midrule
    Sex classification    & ${\sim}9{,}500$  & APPLES, SHHS       & Self-report         & Female\,=\,1; Male\,=\,0. MrOS excluded (all-male). \\
    Sleep efficiency      & ${\sim}13{,}500$ & APPLES, SHHS, MrOS & PSG-derived TST/TIB & TST/TIB\,$<$\,0.85\,=\,poor sleep efficiency (1). STAGES excluded (no score available). \\
    BMI (obese)           & ${\sim}12{,}400$ & APPLES, SHHS, MrOS & Clinical measure    & BMI\,$\geq$\,30\,kg/m$^2$\,=\,obese (WHO definition). \\
    Age-group prediction  & ${\sim}12{,}400$ & APPLES, SHHS, MrOS & Self-report         & 3-class: $<$\,50\,=\,0, 50--64\,=\,1, $\geq$\,65\,=\,2. \\
    Apnea detection$^\S$  & ${\sim}13{,}700$ & All four            & PSG-derived AHI     & AHI\,$\geq$\,15\,events/h\,=\,moderate-to-severe OSA. \\
    Depression screening  & ${\sim}1{,}530$  & APPLES, STAGES     & BDI-II / PHQ-9      & APPLES: BDI-II\,$\leq$\,9\,$\to$\,0 or $\geq$\,20\,$\to$\,1; STAGES: PHQ-9\,$\leq$\,4\,$\to$\,0 or $\geq$\,15\,$\to$\,1. \\
    OSA severity$^\P$     & ${\sim}1{,}080$  & APPLES             & Trial enrollment classification & Non-randomized\,+\,Mild\,$\to$\,0; Moderate\,+\,Severe\,$\to$\,1. All subjects have AHI\,$\geq$\,10 (APPLES eligibility criterion); class~0 contains no normal-AHI subjects. \\
    \bottomrule
    \multicolumn{5}{p{460pt}}{\footnotesize
    $^\S$AHI scoring criteria differ by cohort: Chicago~1999 (APPLES), American Academy
    of Sleep Medicine (AASM)~2007 hp3r (SHHS, MrOS), clinical records (STAGES). \quad
    $^\P$Label from APPLES baseline (Visit~1) trial-assignment categories, not from a raw PSG AHI threshold.
    Non-randomized subjects were excluded from continuous positive airway pressure (CPAP)
    assignment for reasons other than AHI severity.
    The entire cohort has AHI\,$\geq$\,10, so this task classifies severity among OSA patients rather
    than detecting apnea; distinct from the `Apnea detection' task (general population, raw AHI threshold).} \\
  \end{tabular}%
  }
\end{table*}

\subsection{SleepFM foundation encoder}
\label{sec:sleepfm_encoder}

SleepFM~\cite{sleepfm,sleepfm_natmed} is a contrastive foundation model. It maps raw
multichannel PSG into fixed-dimensional per-patch embeddings that serve as the input
representation for all downstream models in this study. We used the publicly available
\texttt{model\_base} checkpoint (5-s patch tokenization, four modality groups, as
described below) and kept the encoder entirely frozen throughout all experiments.
The same encoder was used across all tasks, head architectures, and
context lengths, so any performance difference between experiments is
attributable solely to the downstream head and the amount of temporal
context it receives.

\subsubsection{Architecture}

SleepFM processes each modality group through the same encoder in separate
forward passes; the released checkpoint holds a single set of weights rather
than one encoder per modality~\cite{sleepfm_natmed}. For each
modality group $m \in \{\text{BAS, RESP, EKG, EMG}\}$ with up to $C_m$
channels, the input signal is segmented into non-overlapping 5-s
patches of 640 samples. Each channel's patch is independently
processed by a convolutional tokenizer: 
Spatial pooling then aggregates
across the $C_m$ channel embeddings within each group using an attention-pooling
Transformer encoder layer, yielding one 128-dimensional vector per modality
group per patch. Denoting this single frozen mapping as $f$, for patch $t$:
\begin{equation}
  \mathbf{e}_{m,t} = f\!\bigl(\mathbf{P}_{m,t}\bigr) \in \mathbb{R}^{128},
  \quad m \in \{\mathrm{BAS, RESP, EKG, EMG}\},
  \label{eq:patch_embed}
\end{equation}
where $\mathbf{P}_{m,t} \in \mathbb{R}^{C_m \times 640}$ is the raw signal for modality
group $m$ at patch $t$. The same weights are applied to every group; the
contrastive pretraining objective relies on the signals themselves to separate
the modalities. The four group embeddings are concatenated to form the
full patch representation:
\begin{equation}
  \mathbf{e}_t = \bigl[\mathbf{e}_{\mathrm{BAS},t};\;
                        \mathbf{e}_{\mathrm{RESP},t};\;
                        \mathbf{e}_{\mathrm{EKG},t};\;
                        \mathbf{e}_{\mathrm{EMG},t}\bigr]
               \in \mathbb{R}^{512},
  \label{eq:patch_concat}
\end{equation}
giving the full-night matrix $\mathbf{E} = [\mathbf{e}_1; \ldots; \mathbf{e}_T]
\in \mathbb{R}^{T \times 512}$ used by all downstream heads.
The encoder weights $\{f_m\}$ are frozen throughout all experiments.

\subsubsection{Embedding extraction and storage}

The preprocessed signal files were processed in non-overlapping 5-min
chunks (38,400 samples at 128\,Hz), matching the fixed chunk size SleepFM's internal temporal Transformer was pretrained on (Supplementary Section~S-III.A), with a batch of $B = 16$ chunks per
GPU forward pass. For each modality group, the channel data was assembled
into a tensor of shape $(B,\, C_m^{\max},\, 38{,}400)$, zero-padded in the
channel dimension for absent channels. The frozen encoder returned per-patch
embeddings of shape $(B,\, 60,\, 128)$ per modality group, where
$60 = 38{,}400 / 640$ is the number of 5-s patches per 5-min chunk.

The output for each subject was saved as an array of shape
$[T,\, 4,\, 128]$, where $T$ is the total number of
5-s patches in the recording and the four channels along the
second axis correspond to BAS, RESP, EKG, and EMG in that order. At
training and inference time, this array was memory-mapped and the
required context window was sliced on the fly. The four modality embeddings were concatenated to produce
a $T \times 512$ matrix (four modalities $\times$ 128 dimensions), which
is the input representation consumed by all downstream heads.
Figure~\ref{fig:preprocessing}(b) summarizes this process.

\subsection{Context-window formulation}
\label{sec:context_window}

Let $\mathbf{E} \in \mathbb{R}^{T \times 512}$ (from~\eqref{eq:patch_concat})
denote a subject's full-night embedding matrix, where $T$ is the total number of
5-s patches.
A context window of length $L$ (in minutes) spans
\begin{equation}
  N = 12 L
  \label{eq:N}
\end{equation}
consecutive patches. The model at context $L$ receives
$\mathbf{E}[t : t + N, :]$ as input for some starting position $t$.

\subsubsection{Sequence-to-Label tasks}

For all clinical prediction tasks, each training example is identified by
the pair (subject, window start~$t$), where $t \in [0,\, T - N]$ is the
index of the first patch in the window. All windows from the same subject
share the same night-level label. The strategy for choosing window positions
differs between training, validation, and inference and is described in
\nameref{sec:training} and
\nameref{sec:evaluation}.

\subsection{Downstream sequence heads}
\label{sec:heads}

Three lightweight sequence-modeling architectures were compared. All
heads receive an input tensor $\mathbf{x} \in \mathbb{R}^{B \times N \times 512}$
and a boolean padding mask $\mathbf{m} \in \{0,1\}^{B \times N}$
(1 = padded position excluded from computation), and produce class logits
$\hat{\mathbf{y}} \in \mathbb{R}^{B \times C}$. All heads were trained
from scratch independently for each (task, context length) combination.
The two temporal heads are illustrated in Supplementary~Figure~S-2.

We deliberately kept all three heads small (under 700K parameters) so
that observed performance differences between context lengths reflect the
temporal information available in the window, not the capacity of the head.

\subsubsection{MeanPool — non-temporal baseline}

The MeanPool head applies a masked mean over the time dimension,
discarding all information about temporal order:
\begin{equation}
  \mathbf{z} = \frac{\displaystyle\sum_{n=1}^{N}(1 - m_n)\,\mathbf{x}_n}
                    {\displaystyle\sum_{n=1}^{N}(1 - m_n) + \varepsilon},
  \label{eq:meanpool}
\end{equation}
where $\varepsilon > 0$ prevents division by zero for fully-padded inputs.
The pooled vector $\mathbf{z} \in \mathbb{R}^{512}$ is passed through
dropout and a single linear projection to produce logits:
\begin{equation}
  \hat{\mathbf{y}} = \text{Dropout}(\mathbf{z})\,W + b.
  \label{eq:meanpool_head}
\end{equation}
The head has approximately 1,000 parameters. It serves as the non-temporal
baseline: when MeanPool matches or approaches the recurrent and attention
heads, performance gains at longer context lengths reflect feature
averaging rather than temporal integration.

\subsubsection{LSTM head}

A bidirectional LSTM processes the context window after skipping
padded positions.
Let $\vec{h}_n$ and $\overleftarrow{h}_n$ denote the forward and backward
hidden states at position $n$, with hidden size $d_h$ per direction:
\begin{equation}
  \{\vec{h}_n\},\{\overleftarrow{h}_n\}
  = \BiLSTM\!\bigl(\mathbf{x}_{1:N'};\;\text{hidden}{=}d_h,\;\text{layers}{=}\ell\bigr),
  \label{eq:bilstm}
\end{equation}
where $N'$ is the number of unpadded patches. The final representation
concatenates the last valid states of each direction:
\begin{equation}
  \mathbf{h} = \bigl[\,\vec{h}_{N'};\;\overleftarrow{h}_1\,\bigr]
               \in \mathbb{R}^{2d_h},
  \label{eq:bilstm_concat}
\end{equation}
which is passed through dropout and a linear projection to logits.

For all binary and multi-class tasks, $d_h = 128$ and $\ell = 1$
($\approx$658K parameters).

\subsubsection{Transformer head}

A Transformer encoder with a prepended classification (CLS) token
processes the sequence. The 512-dimensional embeddings are first projected
to a 128-dimensional hidden space:
\begin{equation}
  \tilde{\mathbf{x}}_n = W_{\text{proj}}\,\mathbf{x}_n + b_{\text{proj}},
  \quad \tilde{\mathbf{x}}_n \in \mathbb{R}^{128}.
  \label{eq:proj}
\end{equation}
A learned CLS token $\mathbf{c} \in \mathbb{R}^{128}$ is prepended and fixed
sinusoidal positional encodings are added to the full sequence. A single-layer
Transformer encoder with pre-layer normalization~\cite{prenorm}, 8 attention
heads, and a feed-forward dimension of 512 then processes the extended sequence:
\begin{equation}
  \bigl[\hat{\mathbf{c}},\,\hat{\mathbf{x}}_1,\ldots,\hat{\mathbf{x}}_N\bigr]
  = \text{TransformerEncoder}\!\bigl([\mathbf{c};\,\tilde{\mathbf{x}}_{1:N}],\;
                                      \mathbf{m}'\bigr),
  \label{eq:transformer_enc}
\end{equation}
where $\mathbf{m}' \in \{0,1\}^{N+1}$ is a boolean padding mask with
a fixed non-masked entry at the CLS position. In practice, the cohort
consistency filter (\nameref{sec:datasets}) guarantees that no patch
is ever padded, so $\mathbf{m}'$ contains no true entries and is passed
as \texttt{None} to PyTorch's attention implementation. This causes
PyTorch to dispatch the Flash Attention kernel~\cite{flashattn},
which has $O(N)$ memory complexity instead of $O(N^2)$, and was
essential for training at $N = 2{,}880$ patches (240~min context)
within a 10\,GB GPU memory budget at batch size~32.
The head has approximately 264,000 parameters.

\textbf{Training compute (FLOPs) estimation.} For the compute-scaling
analysis (Extended Data Figure~\ref{fig:extcompute}; Supplementary
Figure~S-9), total training FLOPs per (task, head, context length) are
estimated analytically as (per-step FLOPs) $\times$ (steps per training epoch)
$\times$ (training epochs to the best validation checkpoint), with per-step FLOPs
approximated as $3\times$ the forward-pass cost (forward plus an
approximately $2\times$-forward backward pass). Forward cost is computed
per input patch and summed over all $N$ patches in the window: for the
LSTM, $2\times4d_h(512+d_h)$ (the factor of 2 accounts for both
directions); for the Transformer, $4d_h^2 + 8d_h^2 + 512\,d_h$ (attention
projections, feedforward block, and input projection respectively) plus an
additional $N\,d_h$ term per patch for the $O(N^2)$ self-attention score
computation; and for MeanPool, 512 (the masked-mean pass over each
512-dimensional input embedding; the final linear classifier is applied
once per window and is negligible by comparison). These reduce to
$\approx$655,000 and $\approx$264,000 parameter-equivalent operations per
patch for the LSTM and Transformer respectively, consistent with the
parameter counts above.

\subsection{Training protocol}
\label{sec:training}

\textbf{Window sampling for training and validation.}
At each training epoch, $w = 5$ context windows per subject were drawn uniformly
at random from all valid start positions $[0,\, T - N]$, with overlapping
windows permitted. 
Fixing $w = 5$ across all context lengths equalizes gradient updates per subject
per training epoch (the fairness criterion for an unconfounded context-length
comparison). 

The critical enabler is the overlapping window pool: a naive
non-overlapping strategy yields at most $\lfloor T/N \rfloor = 2$ windows for a
typical 8-h recording at $L = 240$~min, only 2 windows per subject per training
epoch instead of the 5 used throughout, a 60\% shortfall, while the same
recording would supply on the order of 960 windows at 30-s context. Training
exposure would then be confounded with context length. With overlapping starts,
$T - N + 1 = 2{,}881$ valid positions exist at 240~min for the same recording,
so $w = 5$ is achievable at every context length. 

An alternative token-budget schedule ($w \propto 1/L$, keeping total signal per
training epoch constant) was considered and rejected. It equalizes information exposure but
not gradient-update count: at 30~s it would give the model roughly 480 times more
gradient updates per training epoch than at 240~min, trading the confound it removes
(unequal total signal per training epoch) for a larger one (unequal optimization exposure,
effectively a different learning-rate and regularization regime at each context
length). At 240~min it also collapses to a single window per subject per training epoch, too
few for a stable gradient estimate, and more fundamentally it answers a different
question, the compute-optimal allocation across context lengths (Supplementary
Section~S-V), rather than whether context length itself improves performance under
matched optimization. The fixed-$w$ protocol keeps gradient-update count matched
across context lengths at the cost of each subject contributing more raw signal per
training epoch at long context than at short; over the full training run, however, random
start-position sampling means the short-context model still visits most of its
available window space across training epochs, partially offsetting this asymmetry outside
any single training epoch.

For early stopping, $w = 5$ windows per subject were placed at evenly spaced
positions across $[0,\, T - N]$, determined once before training and reused
identically at every training epoch. This provides a deterministic, stable validation
signal at all context lengths.

Detailed explanation of window sampling, the reasons behind selecting this approach, 
and the possible alternative choices are in Supplementary Section~S-V.

\textbf{Optimizer and schedule.}
All heads were trained using AdamW~\cite{adamw} with weight decay $10^{-3}$.
A cosine annealing learning rate schedule was applied over the full training
run (no warm restarts). A learning rate of $10^{-4}$ was used for context
lengths up to 80~min; this was halved to $5 \times 10^{-5}$ for 120~min and
240~min. At long context lengths, training windows drawn from the same overnight
recording are more temporally correlated, reducing the effective gradient diversity
per step; the reduced learning rate compensates for this. Training ran for a
maximum of 40 training epochs with early stopping (patience = 10) on the validation
AUROC. AUROC was chosen as the early-stopping criterion because, under class imbalance, 
cross-entropy loss can decrease monotonically
(reflecting growing confidence in the majority class) while discriminative 
performance has already plateaued

\textbf{Batch size.}
All models were trained with batch size 32 at every context length. No gradient
accumulation was required. This was made possible by two design choices: the
cohort consistency filter (\nameref{sec:datasets}) ensures that all padding
masks within a batch are all-False, and the Flash attention path in the Transformer
head (\nameref{sec:heads}) provides $O(N)$ rather than $O(N^2)$ memory,
allowing the longest context ($N = 2{,}880$) to fit within a single 10\,GB GPU
alongside 31 other samples.

\textbf{Class imbalance.}
For tasks with unequal class prevalence, inverse-frequency class weights were
applied to the cross-entropy loss. The weight for class $c$ was computed as
$w_c = N_{\text{total}} / (C \cdot N_c)$ and normalized so that
$\frac{1}{C}\sum_c w_c = 1$.

\textbf{Post-hoc threshold tuning.}
For binary tasks with minority prevalence below 40\%, the default decision
threshold of 0.5 is miscalibrated. After inference, the threshold was swept
over $t \in [0.01, 0.99]$ on the validation set and the value $t^*$ that
maximized validation balanced accuracy was selected; this threshold was then
applied to the test set. AUROC is unaffected by threshold choice; only balanced
accuracy changes. Per-task tuning gains are reported in Supplementary
Table~S-IX.

\subsection{Context-length sweep design}
\label{sec:sweep}

\begin{figure}[!t]
  \centering
  \includegraphics[width=0.7\columnwidth]{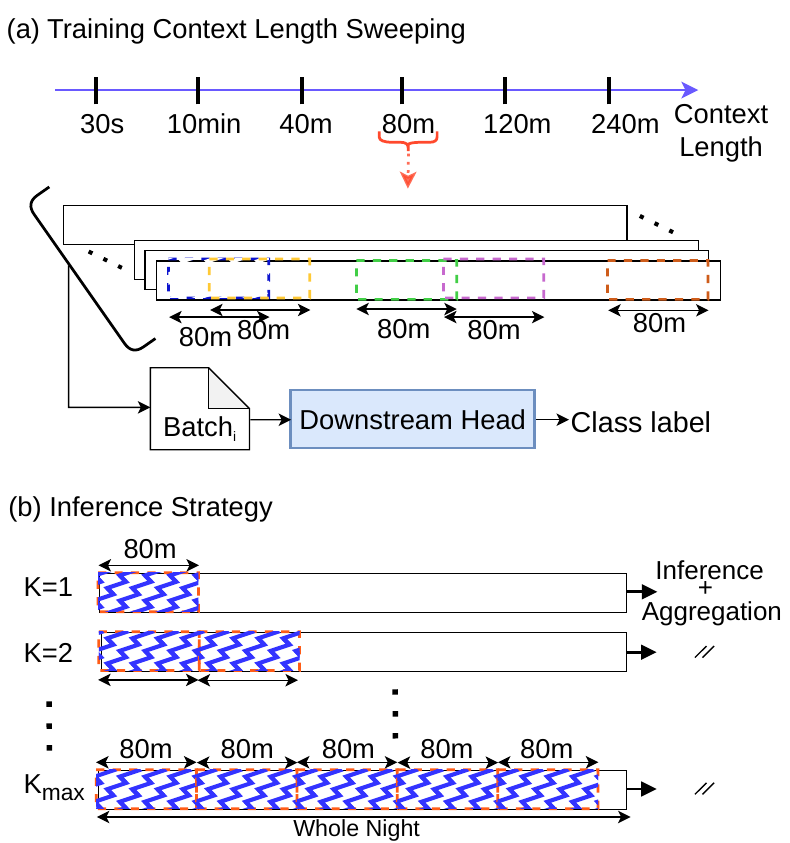}
  \caption{Training context-length sweep and inference aggregation strategy.
  \textbf{(a)} One model is trained per (task, head, $L$) triplet at six
  context lengths from 30~s to 240~min; the encoder is frozen throughout.
  At each context length, $w{=}5$ windows are randomly sampled per
  subject during training.
  \textbf{(b)} Inference aggregation illustrated for an 80-min context
  ($L{=}80$~min, $N{=}960$ five-second patches per window).
  The maximum window count $K_{\max} = \lfloor T / N \rfloor$ is subject-specific:
  it depends on each subject's total recording length~$T$ (in five-second patches)
  and therefore varies across test subjects.
  Subject-level predictions are formed by averaging softmax probabilities
  across $K \leq K_{\max}$ non-overlapping windows.}
  \label{fig:sweep}
\end{figure}

One model was trained per (task, head architecture, context length) triplet.
Six context lengths were evaluated:
\begin{equation}
  L \in \{30\,\text{s},\; 10\,\text{min},\; 40\,\text{min},\;
           80\,\text{min},\; 120\,\text{min},\; 240\,\text{min}\},
  \label{eq:contexts}
\end{equation}
corresponding to $N \in \{6,\, 120,\, 480,\, 960,\, 1{,}440,\, 2{,}880\}$
five-second patches. These lengths span approximately three decades on a
logarithmic scale (0.5~min to 240~min). The upper end of 240~min reflects two
binding constraints rather than an attempt to approximate a full night: it is the
longest context at which every subject across all four cohorts still satisfies the
recording-length consistency filter (\nameref{sec:datasets}), so extending it
further would have disproportionately excluded cohorts with shorter recordings and
shrunk the sample compared across context lengths; and, for the Transformer head, it
is close to the practical memory ceiling of a single accelerator even with Flash
Attention's linear-memory attention kernel, whose cost still scales with the number
of input patches (\nameref{sec:heads}).


The six context lengths are designed to test the four hypotheses (H1--H4)
stated in the Introduction. Briefly: H1 asks whether AUROC saturates at a
task-specific threshold~$L^*$; H2 whether performance saturates after a small
number of inference windows~$K$ at fixed~$L$; H3 whether temporal heads
outperform MeanPool specifically at long contexts; and H4 whether equal-budget
configurations ($L \times K = \text{const.}$) perform equivalently regardless
of the $L/K$ split.
Figure~\ref{fig:sweep}(a) illustrates the sweep design.

\subsection{Evaluation protocol}
\label{sec:evaluation}

\subsubsection{Metrics}

AUROC is the primary metric for all clinical prediction tasks; for the
three-class age task, macro-averaged one-vs-rest AUROC is used.
For all binary tasks, balanced accuracy at a validation-optimized threshold
$t^*$ is reported in Supplementary~Table~S-XV; for tasks with near-balanced
prevalence
(sex, apnea) balanced accuracy closely tracks accuracy, while for heavily imbalanced tasks
(OSA: $\sim$14\% minority; depression: $\sim$10\%) it provides the
primary operational metric:
\begin{equation}
  \text{BalAcc}(t^*) = \frac{1}{2}\!\left(
    \frac{\text{TP}}{\text{TP}+\text{FN}} + \frac{\text{TN}}{\text{TN}+\text{FP}}
  \right).
  \label{eq:balacc}
\end{equation}

\subsubsection{Inference windows and subject-level aggregation}

A key question in this study is whether aggregating predictions from multiple
short-context windows can substitute for a single longer-context window when
both process the same total amount of signal. Answering this requires
disentangling two independently controllable factors: the context length~$L$
(a training-time choice) and the number of windows averaged per subject at
prediction time. To enable this analysis, inference
computes and stores per-window softmax probabilities for all
$\lfloor T/N \rfloor$ non-overlapping, stride-$N$ windows of each recording.
Non-overlapping windows provide systematic, non-redundant coverage of the
full night and define the maximum useful aggregation count for a given subject.

Subject-level predictions are then formed by averaging softmax probabilities
across $K$ windows selected from the stored inference outputs:
\begin{equation}
  \hat{p}_{\mathrm{subj}} = \frac{1}{K}
  \sum_{k=1}^{K} \hat{p}^{(k)},
  \label{eq:aggregation}
\end{equation}
where $K$ ranges from 1 (a single window) up to a subject-specific ceiling:
\begin{equation}
  K_{\max}(s) = \left\lfloor \frac{T_s}{N} \right\rfloor
              = \left\lfloor \frac{T_s}{12L} \right\rfloor,
  \label{eq:kmax}
\end{equation}
where $T_s$ is the total number of patches for subject $s$.
$K_{\max}$ varies across subjects because recordings differ in length;
for typical 7--9~h PSGs at 120--240~min context,
$K_{\max}{\approx}2$--4, so $K{=}5$ is unavailable at those contexts. Subject-level
AUROC is computed from the resulting scalar scores across test subjects.
Mean-probability aggregation is the primary strategy; majority-vote
aggregation (hard voting at $t{=}0.5$) is compared for threshold-based
metrics (accuracy, balanced accuracy) in Supplementary~Table~S-IV.
AUROC is unaffected by this choice because both strategies derive
subject-level scores from the same mean probabilities.
Figure~\ref{fig:sweep}(b) illustrates the inference aggregation procedure.

\subsubsection{Iso-budget analysis}

The iso-budget analysis constructs a two-dimensional $(L, K)$ grid in
which each cell gives the test AUROC achieved by a model trained at
context length $L$ and aggregating $K$ windows at inference.
The total signal budget consumed per subject is:
\begin{equation}
  B = L \times K \quad \text{(minutes)},
  \label{eq:budget}
\end{equation}
and points sharing the same $B$ define an \emph{iso-budget contour}.
H4 predicts that AUROC is approximately constant along each contour:
\begin{multline}
  \text{AUROC}(L_1,\,K_1) \approx \text{AUROC}(L_2,\,K_2) \\
  \text{whenever } L_1 K_1 = L_2 K_2 = B.
  \label{eq:H4}
\end{multline}
Deviations from~\eqref{eq:H4} reveal whether training context length
provides information beyond what aggregation of short windows can recover.

\subsubsection{Saturation threshold $L^*$}

For each (task, head) pair, the saturation threshold is defined as the
smallest context length achieving within 0.005 AUROC of the best performance:
\begin{equation}
  L^* = \min\!\Bigl\{L :\;
  \text{AUROC}(L) \geq \max_{L'}\,\text{AUROC}(L') - 0.005\Bigr\}.
  \label{eq:lstar}
\end{equation}
$L^*$ represents the minimum context at which performance is near-optimal
and serves as the practical deployment recommendation for each task.

\subsubsection{Context-length extrapolation (scaling-law analysis)}
\label{sec:extrapolation}

Motivated by scaling-law analyses in large language model research, where a small
set of cheap training runs is used to fit a smooth function relating downstream
performance to training compute or context, and that fit is then used to forecast
performance at a much larger, more expensive scale~\cite{chinchilla,montgomery2025},
we asked whether an analogous relationship holds for context length in this
setting. For each task (Transformer head, test split, $K = K_{\max}$), we fit a power-law saturation curve,
\begin{equation}
  \text{AUROC}(L) = c - a\,L^{-b},
  \label{eq:powerlaw}
\end{equation}
using only the four cheapest context lengths (30~s, 10, 40, and 80~min), and used
the fit to predict AUROC at the two most expensive, held-out context lengths (120
and 240~min), which never entered the fit. Predicted values were compared against
the actual observed values at those two context lengths. As a sensitivity check,
the same procedure was repeated using only three (30~s, 10, 40~min) and two
(30~s, 10~min) cheap context lengths to fit the curve. Full results, including the
per-task fit quality and the sensitivity analysis, are reported in
Supplementary~Section~S-XVII.M.

\subsubsection{Confidence intervals}

95\% bootstrap confidence intervals were computed via subject-level resampling
(1,000 bootstrap samples). Resampling at the subject level is preferred because
subjects are the independent units of inference; window-level resampling would
underestimate variance by ignoring the correlation between windows from the
same subject. Confidence intervals are used for saturation curve error bands
and are obtained for all tasks and heads at the saturation context
(Supplementary~Table~S-XV); for AUROC and balanced accuracy they are also
reported there.

\subsubsection{Gain decomposition}
\label{sec:waterfall}

To attribute the total AUROC improvement over a minimal baseline to its
component sources, we decompose the gain additively across three factors:
inference-time aggregation ($K$), training context length ($L$), and head
architecture.
Let $A(L, K, \text{arch})$ denote test AUROC for a model trained at context
$L$, aggregated over $K$ windows, with head architecture arch (MP\,=\,MeanPool).
The baseline is the weakest operating point (MP, $L_0 = 30$~s, $K = 1$):
\begin{align}
  \Delta_K              &= A(L_0,\;K_{\max},\;\text{MP}) - A(L_0,\;1,\;\text{MP}),
                        \label{eq:delta_k}\\
  \Delta_L              &= A(L_{\max},\;K_{\max},\;\text{MP}) - A(L_0,\;K_{\max},\;\text{MP}),
                        \label{eq:delta_L}\\
  \Delta_{\mathrm{arch}}&= A(L_{\max},\;K_{\max},\;\text{head}) - A(L_{\max},\;K_{\max},\;\text{MP}),
                        \label{eq:delta_arch}
\end{align}
where $L_{\max} = 240$~min is the longest context evaluated. A common endpoint
is used in place of each task's own saturation context $L^*$ so that all tasks
are decomposed on the same scale; tasks that peak before 240~min, such as OSA
severity, are therefore represented conservatively.
The total gain $\Delta_{\mathrm{total}} = \Delta_K + \Delta_L + \Delta_{\mathrm{arch}}$
is the AUROC improvement from the baseline to the best operating point.
Each factor is estimated at a fixed value of all others, so the
decomposition is exact by construction (no residual term). The ordering
(aggregation $\to$ context $\to$ architecture) reflects the deployment
sequence: a practitioner first exhausts cheap aggregation, then chooses the
training context, and finally selects the head.

\subsection{Channel count comparison}
\label{sec:channel_comparison}

To assess the effect of channel richness on clinical prediction, we ran two parallel
versions of the context-length sweep that differ only in the number of channels
preprocessed per recording. In the \emph{reduced-channel} run (corresponding to
all main paper results), approximately 7--8 channels were retained per recording
(BAS: up to 4; RESP: 1; EKG: 1; EMG: 1--2), covering the two central EEG
derivations, bilateral EOG, primary airflow, cardiac, and chin/leg EMG. These
are caps rather than typical values: SHHS supplies six channels per recording,
because its release carries a single generic EEG channel and no leg EMG.
Per-cohort channel availability, and the cases where the respiratory slot
resolves to effort rather than airflow, are given in Supplementary
Section~S-II. In the
\emph{full-channel} run, the complete SleepFM channel capacity was used (BAS: up
to 10; RESP: up to 7; EKG: up to 2; EMG: up to 4), adding occipital and frontal EEG
leads, additional respiratory signals (thoracic and abdominal effort belts, SpO$_2$,
heart rate, snoring, respiratory rate), and a second EKG lead where available.
Both runs share identical subject partitions, head architectures, training
hyperparameters, and context lengths, so any AUROC difference is attributable
solely to the richer channel set.

\subsection{Modality group ablation}
\label{sec:modality_ablation}

To quantify the contribution of each PSG modality group to downstream clinical
prediction, we trained separate LSTM heads with one or more SleepFM modality
groups set to zero at both training and inference time. Zeroing is applied to the
$[T \times 4 \times 128]$ embedding copy before it is flattened to
$[T \times 512]$ and passed to the head. This training-time ablation measures the peak capability
of each channel subset: the head fully adapts its weights to the available
modalities. It is distinct from zeroing at inference only (which measures
deployment robustness of a pretrained full-channel model, and can be performed
without retraining).

Five ablation conditions were evaluated on the five main tasks selected for high AUROC and
sufficient test-set size ($N_{\text{test}} \geq 1{,}400$):

\begin{enumerate}
  \item \textbf{No BAS}: RESP\,+\,EKG\,+\,EMG active; BAS zeroed.
  \item \textbf{No RESP}: BAS\,+\,EKG\,+\,EMG active; RESP zeroed.
  \item \textbf{No EKG}: BAS\,+\,RESP\,+\,EMG active; EKG\ zeroed.
  \item \textbf{Cardiorespiratory only}: RESP\,+\,EKG active; BAS\, and EMG zeroed.
  \item \textbf{BAS only}: RESP\,+\,EKG\,+\,EMG zeroed; BAS active.

The ablation was run at $L = 120$min for sex, apnea, sleep efficiency, and age. BMI was ablated at $L = 40$min instead, since its saturation context is well below 120min, and 40min was the shortest context in the sweep grid that still guarantees $K_{\max} \geq 1$ for every test subject.
\end{enumerate}

\subsection{Comparison across independently pretrained encoders}
\label{sec:tsfm_baselines}

All primary experiments above use SleepFM as the signal encoder. To assess whether the 
observed task-specific sensitivity to context length extends beyond a single pretrained 
representation, we repeated the context-length analysis using three additional frozen 
encoders: OSF~\cite{osf}, PhysioOmni~\cite{physioomni}, and Mantis~\cite{mantis}. 
These models were selected to provide complementary pretraining regimes, ranging from 
sleep-specific PSG pretraining to general physiological and general time-series pretraining. 
OSF, published subsequently at ICML 2026, is pretrained on large-scale overnight PSG using 
a contrastive objective and therefore provides the closest comparison to SleepFM. 
PhysioOmni is pretrained on broader physiological and brain-computer-interface datasets, 
including EEG, EOG, ECG, and EMG, whereas Mantis is a lightweight (approximately 8M parameters) 
general-purpose time-series model pretrained on non-physiological time-series data. 
This selection allowed us to examine whether the context-length patterns extend beyond 
sleep-specific or physiological pretraining.

The same evaluation framework was used across encoders: task labels and subject-level 
partitions were retained, and the same LSTM and Transformer sequence heads, 
six context lengths, and $K$-aggregated evaluation protocol were applied. 
Because none of the three encoders natively supports the longest input sequences evaluated here, 
each was used as a short-segment embedder, with temporal information integrated by the sequence 
head operating on its per-segment embeddings. OSF and Mantis process non-overlapping 30-s epochs, 
while PhysioOmni was evaluated at the same 30-s granularity to maintain a consistent temporal 
resolution across encoders.

Input channels were determined by each encoder's supported architecture and pretraining 
configuration. OSF requires the full complement of respiratory and cardiac channels used 
in the full-channel configuration (\nameref{sec:channel_comparison}) and was therefore evaluated 
using that SleepFM configuration. 
PhysioOmni and Mantis were evaluated using the reduced-channel 
configuration used throughout the main experiments.
The apnea task was not evaluated with PhysioOmni 
because its released architecture does not include a respiratory-signal pathway.

For each encoder, we first evaluated the backbone with all weights frozen, following the 
probing protocol used for SleepFM. We additionally evaluated parameter-efficient fine-tuning 
using low-rank adaptation (LoRA), initialized from the corresponding frozen-encoder 
sequence head. Unlike frozen probing, LoRA fine-tuning requires backpropagation through the encoder 
from the raw signal, resulting in substantially greater computational cost as context length 
increases. Accordingly, fine-tuning 
was evaluated over the (encoder, task, context, head) combinations for which training was computationally 
feasible; the resulting coverage is reported explicitly in Supplementary Section~S-XVIII.D and in the
corresponding results. Coverage differs by encoder, and for Mantis also by head: its fine-tuning runs
used the LSTM head only, so its fine-tuned results are compared against LSTM-head frozen results rather
than the Transformer-head frozen results used for OSF and PhysioOmni. All reported fine-tuning results 
use the same initialization and training protocol across the evaluated context lengths for a given encoder.
\backmatter

\bmhead{Supplementary information}
Supplementary Information is available for this paper.

\bmhead{Acknowledgements}
MdZ is currently an employee of Ouraring Inc. His contributions to this work, as well as the 
statements and opinions expressed, are solely his own and do not represent the official 
views of Ouraring Inc. 

This research has been conducted using the STAGES - Stanford Technology, Analytics and 
Genomics in Sleep Resource funded by the Klarman Family Foundation. The investigators 
of the STAGES study contributed to the design and implementation of the STAGES cohort 
and/or provided data and/or collected biospecimens, but did not necessarily 
participate in the analysis or writing of this report. The full list of STAGES 
investigators can be found at the project website.

The National Sleep Research Resource was supported by the U.S. National Institutes of 
Health, National Heart Lung and Blood Institute (R24 HL114473, 75N92019R002).

The authors used Claude Sonnet 5 (Anthropic) to check the grammar and refine 
the language of portions of the manuscript; all final content was reviewed and 
approved by the authors.

\section*{Declarations}

\bmhead{Funding}
This work was supported by the Natural Sciences and Engineering Research Council of Canada (NSERC) under Grant RGPIN-2021-03924 (MF).

\bmhead{Ethics approval and consent to participate}
All datasets were accessed through the National Sleep Research Resource (NSRR)
under approved data use agreements. The experimental procedures were approved by
ÉTS Research Ethics Committee (H20230702). All participants provided informed
consent to the original data-collection studies.

\bmhead{Data availability}
The datasets analyzed are available through the National Sleep Research Resource
(NSRR) at \url{https://sleepdata.org/}.

\bmhead{Code availability}
Source code is publicly available at
\url{https://github.com/boshrakh95/NSRR-tools.git}.


\begin{figure*}[htbp]
  {\centering\includegraphics[width=\textwidth]{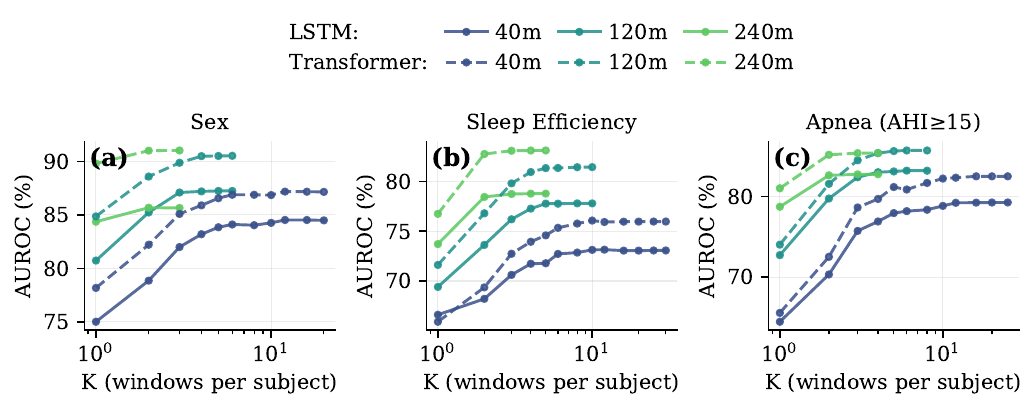}\par}
  \refstepcounter{edfig}\label{fig:extkagg}
  \noindent\textbf{Extended Data Fig.~\theedfig.} $K$-aggregation curves
  for three representative tasks (LSTM and
  Transformer, reduced-channel) at $L \in \{40, 120,
  240\}$~min. Each line shows AUROC as inference windows accumulate from
  $K{=}1$ to $K_{\max}$. \textbf{(a)}~Sex shows $L$-dependent saturation
  speed for both heads. \textbf{(b)}~Sleep efficiency shows
  context-irreplaceable behavior for both heads: even $K_{\max}$ at
  $L{=}40$~min cannot reach $L{=}120$~min performance at any $K$.
  \textbf{(c)}~Apnea shows progressive head divergence: both heads begin
  nearly tied at $K{=}1$, but the Transformer gains more per additional
  window, widening the head gap with $K$. Supplementary~Figure~S-8 shows
  the additional tasks.
\end{figure*}

\begin{figure}[htbp]
  {\centering\includegraphics[width=\columnwidth]{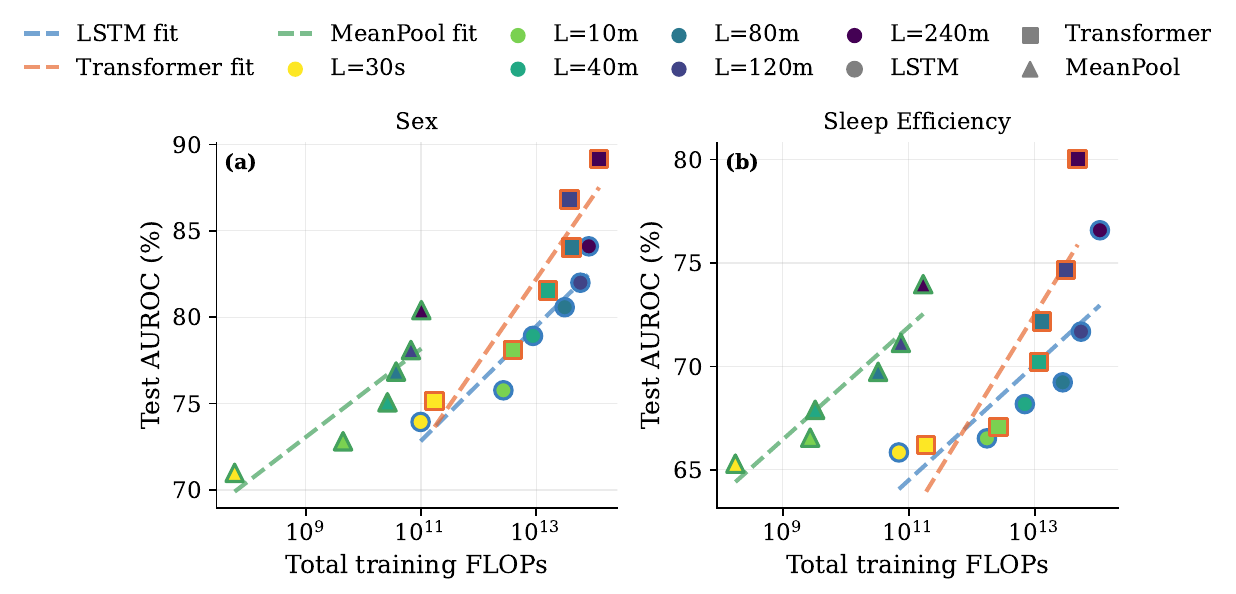}\par}
  \refstepcounter{edfig}\label{fig:extcompute}
  \noindent\textbf{Extended Data Fig.~\theedfig.} Test AUROC versus
  total training compute (FLOPs) for two representative tasks,
  with a power-law fit per sequence head. Point color denotes
  training context length~$L$; marker shape denotes head architecture.
  \textbf{(a)}~Sex shows a stable head ranking across the
  full compute range available to each architecture.
  \textbf{(b)}~Sleep efficiency shows a steepest Transformer slope, 
  consistent with it being the most context-sensitive task.
  MeanPool occupies a lower FLOPs range than LSTM and Transformer because
  its per-step cost does not scale with hidden-state dimension (Methods,
  \nameref{sec:heads}). Supplementary~Figure~S-9 shows the remaining
  tasks.
\end{figure}

\begin{figure}[htbp]
  {\centering\includegraphics[width=\columnwidth]{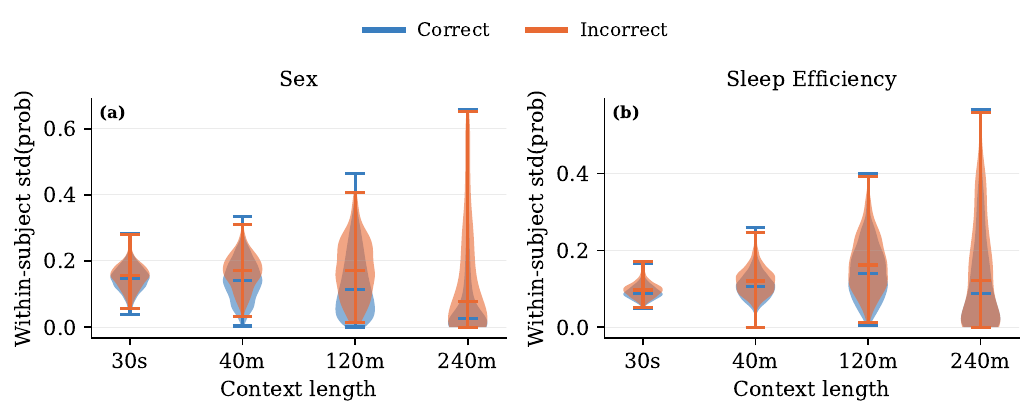}\par}
  \refstepcounter{edfig}\label{fig:extvariance}
  \noindent\textbf{Extended Data Fig.~\theedfig.} Within-subject
  prediction standard deviation (std of per-window probabilities,
  $K_{\max}$) for correctly classified (blue) and incorrectly classified
  (orange) subjects at four context lengths (30~s, 40~min, 120~min,
  240~min; Transformer, reduced-channel).
  \textbf{(a)}~Sex: the two distributions overlap at 30~s
  and diverge with context length; by 240~min, correctly
  classified subjects have near-zero variance while incorrectly classified
  subjects span a wide, high-variance distribution.
  \textbf{(b)}~Sleep efficiency: separation develops more slowly and the
  correctly classified distribution remains moderately wide even at
  240~min, consistent with this task's harder discriminability.
  Supplementary~Figure~S-20 shows the remaining tasks.
\end{figure}


\begin{thebibliography}{00}

\bibitem{nsrr}
Zhang, G.-Q. et al.
The National Sleep Research Resource: towards a sleep data commons.
\emph{J. Am. Med. Inform. Assoc.} \textbf{25,} 1351--1358; 10.1093/jamia/ocy064 (2018).

\bibitem{cappuccio2011}
Cappuccio, F. P., Cooper, D., D'Elia, L., Strazzullo, P. \& Miller, M. A.
Sleep duration predicts cardiovascular outcomes: a systematic review and
meta-analysis of prospective studies.
\emph{Eur. Heart J.} \textbf{32,} 1484--1492 (2011).

\bibitem{taheri2004}
Taheri, S., Lin, L., Austin, D., Young, T. \& Mignot, E.
Short sleep duration is associated with reduced leptin, elevated ghrelin,
and increased body mass index.
\emph{PLoS Med.} \textbf{1,} e62 (2004).

\bibitem{scullin2015}
Scullin, M. K. \& Bliwise, D. L.
Sleep, cognition, and normal aging: integrating a half century of
multidisciplinary research.
\emph{Perspect. Psychol. Sci.} \textbf{10,} 97--137 (2015).

\bibitem{hertenstein2019}
Hertenstein, E. et al.
Insomnia as a predictor of mental disorders: a systematic review and
meta-analysis.
\emph{Sleep Med. Rev.} \textbf{43,} 96--105 (2019).

\bibitem{usleep}
Perslev, M. et al.
U-Sleep: resilient high-frequency sleep staging.
\emph{npj Digit. Med.} \textbf{4,} 72 (2021).

\bibitem{baker2026}
Yousefi Jamarani, Z., Baker, F. C., de Zambotti, M. \& Forouzanfar, M.
DeepArousal-Net: a multi-block recurrent deep learning model for proactive
forecasting of non-apneic arousals from multichannel PSG.
\emph{IEEE Trans. Biomed. Eng.} \textbf{73,} 1003--1014 (2026).

\bibitem{stephansen2018}
Stephansen, J. B. et al.
Neural network analysis of sleep stages enables efficient diagnosis of
narcolepsy.
\emph{Nat. Commun.} \textbf{9,} 5229 (2018).

\bibitem{seqsleepnet}
Phan, H., Andreotti, F., Cooray, N., Ch\'{e}n, O. Y. \& De Vos, M.
SeqSleepNet: end-to-end hierarchical recurrent neural network for
sequence-to-sequence automatic sleep staging.
\emph{IEEE Trans. Neural Syst. Rehabil. Eng.} \textbf{27,} 400--410 (2019).

\bibitem{sleeptransformer}
Phan, H. et al.
SleepTransformer: automatic sleep staging with interpretability and
uncertainty quantification.
\emph{IEEE Trans. Biomed. Eng.} \textbf{69,} 2456--2467 (2022).

\bibitem{lseqsleepnet}
Phan, H. et al.
L-SeqSleepNet: whole-cycle long sequence modeling for automatic sleep
staging.
\emph{IEEE J. Biomed. Health Inform.} \textbf{27,} 4748--4757 (2023).

\bibitem{lookaroundnet}
Sverrisson, T. \& Gudmundsson, S.
LookAroundNet: extending temporal context with transformers for clinically
viable EEG seizure detection.
Preprint at \url{https://arxiv.org/abs/2601.06016} (2026).

\bibitem{iitnet}
Seo, H. et al.
Intra- and inter-epoch temporal context network (IITNet) using sub-epoch
features for automatic sleep scoring on raw single-channel EEG.
\emph{Biomed. Signal Process. Control} \textbf{61,} 102037 (2020).

\bibitem{sleepfm}
Thapa, R. et al.
SleepFM: multi-modal representation learning for sleep across brain
activity, ECG and respiratory signals.
\emph{Proc. Mach. Learn. Res.} \textbf{235,} 48019--48037 (2024).

\bibitem{osf}
Shuai, Z., Xu, Z., Yang, D., Wang, W. \& Yang, Y.
OSF: on pre-training and scaling of sleep foundation models.
in \emph{Proc. Int. Conf. Mach. Learn. (ICML)} (2026).
Preprint at \url{https://arxiv.org/abs/2603.00190}.

\bibitem{sleepmami}
Park, K. et al.
SleepMaMi: a universal sleep foundation model for integrating macro- and
micro-structures.
Preprint at \url{https://arxiv.org/abs/2602.07628} (2026).

\bibitem{sleepfounder}
Nie, G. et al.
A zero-burden sleep foundation model built on cardiorespiratory signals
from 800{,}000+ hours of multi-ethnic sleep recordings.
Preprint at \emph{medRxiv} \url{https://doi.org/10.1101/2025.09.06.25335216} (2025).

\bibitem{sleepfm_natmed}
Thapa, R. et al.
A multimodal sleep foundation model for disease prediction.
\emph{Nat. Med.} \textbf{32,} 752--762 (2026).

\bibitem{foundmod_psg}
Coon, W., Ogg, M.
Sleep EEG foundation models reveal within-stage microstructure that improves
health screening beyond traditional stages.
\emph{npj Digit. Med.} \url{https://doi.org/10.1038/s41746-026-02970-2} (2026).

\bibitem{fox2025}
Fox, B. et al.
A foundational transformer leveraging full night, multichannel sleep study
data accurately classifies sleep stages.
\emph{Sleep} \textbf{48,} zsaf061 (2025).

\bibitem{chinchilla}
Hoffmann, J. et al.
Training compute-optimal large language models.
in \emph{Adv. Neural Inf. Process. Syst.} \textbf{35} (2022).

\bibitem{montgomery2025}
Montgomery, K. et al.
Predicting task performance with context-aware scaling laws.
Preprint at \url{https://arxiv.org/abs/2510.14919} (2025).

\bibitem{ehrscaling}
Zhang, S. et al.
Exploring scaling laws for EHR foundation models.
Preprint at \url{https://arxiv.org/abs/2505.22964} (2025).

\bibitem{shhs}
Quan, S. F. et al.
The Sleep Heart Health Study: design, rationale, and methods.
\emph{Sleep} \textbf{20,} 1077--1085 (1997).

\bibitem{shhs_data}
The National Sleep Research Resource.
Sleep Heart Health Study (SHHS).
\emph{sleepdata.org} \url{https://sleepdata.org/datasets/shhs} (accessed 2026).

\bibitem{mros}
Blackwell, T. et al.
Associations between sleep architecture and sleep-disordered breathing and
cognition in older community-dwelling men: the Osteoporotic Fractures in Men
Sleep Study.
\emph{J. Am. Geriatr. Soc.} \textbf{59,} 2217--2225; 10.1111/j.1532-5415.2011.03731.x (2011).

\bibitem{apples}
Quan, S. F. et al.
The association between obstructive sleep apnea and neurocognitive
performance---the Apnea Positive Pressure Long-term Efficacy Study (APPLES).
\emph{Sleep} \textbf{34,} 303--314; 10.1093/sleep/34.3.303 (2011).

\bibitem{stages}
Goldstein, A. L. et al.
The Stanford Technology Analytics and Genomics in Sleep (STAGES) cohort
study: insights into the prevalence and characteristics of central
disorders of hypersomnolence.
\emph{J. Clin. Sleep Med.} \textbf{16,} 1901--1910 (2020).

\bibitem{stages_data}
The National Sleep Research Resource.
Stanford Technology Analytics and Genomics in Sleep (STAGES).
\emph{sleepdata.org} \url{https://sleepdata.org/datasets/stages} (accessed 2026).

\bibitem{siegersma2022}
Siegersma, K. R. et al.
Deep neural networks reveal novel sex-specific electrocardiographic
features relevant for mortality risk.
\emph{Eur. Heart J. Digit. Health} \textbf{3,} 245--254 (2022).

\bibitem{rehman2025}
Rehman, A. et al.
Exploring the role of chin electromyography in automatic sleep stage
scoring.
\emph{Heliyon} \textbf{11,} e42122 (2025).

\bibitem{physioomni}
Jiang, W.-B., Fu, X., Ding, Y. \& Guan, C.
Towards robust multimodal physiological foundation models: handling
arbitrary missing modalities.
Preprint at \url{https://arxiv.org/abs/2504.19596} (2026).

\bibitem{mantis}
Feofanov, V. et al.
Mantis: lightweight foundation model for time series classification.
in \emph{Proc. Int. Conf. Mach. Learn. (ICML)} (2026).

\bibitem{brinkkjaer2022}
Brink-Kj\ae r, A. et al.
Age estimation from sleep studies using deep learning predicts life
expectancy.
\emph{npj Digit. Med.} \textbf{5,} 103 (2022).

\bibitem{attnsleep}
Eldele, E. et al.
An attention-based deep learning approach for sleep stage classification
with single-channel EEG.
\emph{IEEE Trans. Neural Syst. Rehabil. Eng.} \textbf{29,} 809--818 (2021).

\bibitem{eegconformer}
Song, Y., Zheng, Q., Liu, B. \& Gao, X.
EEG Conformer: convolutional transformer for EEG decoding and
visualization.
\emph{IEEE Trans. Neural Syst. Rehabil. Eng.} \textbf{31,} 710--719 (2023).

\bibitem{zeng2023}
Zeng, A., Chen, M., Zhang, L. \& Xu, Q.
Are transformers effective for time series forecasting?
in \emph{Proc. AAAI Conf. Artif. Intell.} \textbf{37,} 11121--11128 (2023).

\bibitem{attia2019}
Attia, Z. I. et al.
Age and sex estimation using artificial intelligence from standard
12-lead ECGs.
\emph{Circ. Arrhythm. Electrophysiol.} \textbf{12,} e007284 (2019).

\bibitem{sridhar2020}
Sridhar, N. et al.
Deep learning for automated sleep staging using instantaneous heart rate.
\emph{npj Digit. Med.} \textbf{3,} 106 (2020).

\bibitem{coresleep}
Kontras, K., Chatzichristos, C., Phan, H., Suykens, J. A. K. \& De Vos, M.
CoRe-Sleep: a multimodal fusion framework for time series robust to
imperfect modalities.
\emph{IEEE Trans. Neural Syst. Rehabil. Eng.} \textbf{32,} 840--849 (2024).

\bibitem{khayretdinova2024}
Khayretdinova, M. et al.
Prediction of brain sex from EEG: using large-scale heterogeneous
dataset for developing a highly accurate and interpretable ML model.
\emph{NeuroImage} \textbf{285,} 120495 (2024).

\bibitem{engemann2022}
Engemann, D. A. et al.
A reusable benchmark of brain-age prediction from M/EEG resting-state
signals.
\emph{NeuroImage} \textbf{262,} 119521 (2022).

\bibitem{rk2aasm}
Moser, D. et al.
Sleep classification according to AASM and Rechtschaffen \& Kales: effects
on sleep scoring parameters.
\emph{Sleep} \textbf{32,} 139--149 (2009).

\bibitem{prenorm}
Xiong, R. et al.
On layer normalization in the transformer architecture.
in \emph{Proc. Mach. Learn. Res.} \textbf{119,} 10524--10533 (2020).

\bibitem{flashattn}
Dao, T., Fu, D., Ermon, S., Rudra, A. \& R\'{e}, C.
FlashAttention: fast and memory-efficient exact attention with IO-awareness.
\emph{Adv. Neural Inf. Process. Syst.} \textbf{35,} 16344--16359 (2022).

\bibitem{adamw}
Loshchilov, I. \& Hutter, F.
Decoupled weight decay regularization.
in \emph{Int. Conf. Learn. Represent.} (2019).

\end{thebibliography}
\end{document}